\documentclass[10pt,twocolumn,letterpaper]{article}
\usepackage[pagenumbers]{cvpr}

\usepackage[step=10]{microtype}

\usepackage[utf8]{inputenc}
\usepackage{array,tabularx,multirow,placeins,stfloats}

\usepackage{float}

\usepackage{mathtools}

\usepackage{needspace}

\usepackage{indentfirst}

\makeatletter
\AtBeginDocument{%
  \@ifundefined{b@ref01}{%
    \@ifundefined{r@app:datasets}{
\newlabel{sec:1}{{1}{1}{\texorpdfstring {\hskip -1em.~}{}Introduction}{section.1}{}}
\newlabel{sec:1@cref}{{[section][1][]1}{[1][1][]1}{}{}{}}
\newlabel{fig:1}{{1}{2}{Restoration difficulties and the guidance used by CoDAR-Net. (a) Structural guidance alone may leave local degradation unresolved. (b) Degradation guidance without sufficient structural constraints may distort anatomical details. (c) CoDAR-Net combines spatial priors and global degradation metadata to guide regional restoration and structural preservation}{figure.caption.1}{}}
\newlabel{fig:1@cref}{{[figure][1][]1}{[1][2][]2}{}{}{}}
\newlabel{sec:2}{{2}{2}{\texorpdfstring {\hskip -1em.~}{}Related work}{section.2}{}}
\newlabel{sec:2@cref}{{[section][2][]2}{[1][2][]2}{}{}{}}
\newlabel{sec:2.1}{{2.1}{2}{\texorpdfstring {\hskip -1em.~}{}Fundus image enhancement and restoration}{subsection.2.1}{}}
\newlabel{sec:2.1@cref}{{[subsection][1][2]2.1}{[1][2][]2}{}{}{}}
\newlabel{sec:2.2}{{2.2}{2}{\texorpdfstring {\hskip -1em.~}{}Structure-aware fundus image enhancement}{subsection.2.2}{}}
\newlabel{sec:2.2@cref}{{[subsection][2][2]2.2}{[1][2][]2}{}{}{}}
\newlabel{sec:2.3}{{2.3}{2}{\texorpdfstring {\hskip -1em.~}{}Degradation-aware fundus image enhancement}{subsection.2.3}{}}
\newlabel{sec:2.3@cref}{{[subsection][3][2]2.3}{[1][2][]2}{}{}{}}
\newlabel{sec:3}{{3}{3}{\texorpdfstring {\hskip -1em.~}{}Method}{section.3}{}}
\newlabel{sec:3@cref}{{[section][3][]3}{[1][3][]3}{}{}{}}
\newlabel{sec:3.1}{{3.1}{3}{\texorpdfstring {\hskip -1em.~}{}Problem formulation and overview}{subsection.3.1}{}}
\newlabel{sec:3.1@cref}{{[subsection][1][3]3.1}{[1][3][]3}{}{}{}}
\newlabel{eq:1}{{1}{3}{\texorpdfstring {\hskip -1em.~}{}Problem formulation and overview}{equation.1}{}}
\newlabel{eq:1@cref}{{[equation][1][]1}{[1][3][]3}{}{}{}}
\newlabel{sec:3.2}{{3.2}{3}{\texorpdfstring {\hskip -1em.~}{}Structure and degradation map construction}{subsection.3.2}{}}
\newlabel{sec:3.2@cref}{{[subsection][2][3]3.2}{[1][3][]3}{}{}{}}
\newlabel{tab:1}{{1}{3}{Channel names and types. The three-channel color-coded SDM is concatenated with nine single-channel region masks to form a 12-channel spatial conditioning input. The masks cover normal regions, four degradation types, three anatomical structures, and structural edges}{table.caption.3}{}}
\newlabel{tab:1@cref}{{[table][1][]1}{[1][3][]3}{}{}{}}
\newlabel{sec:3.3}{{3.3}{3}{\texorpdfstring {\hskip -1em.~}{}Multilevel visual encoding and SDM-guided fusion}{subsection.3.3}{}}
\newlabel{sec:3.3@cref}{{[subsection][3][3]3.3}{[1][3][]3}{}{}{}}
\newlabel{fig:2}{{2}{4}{ADPG pipeline. Feature extraction, K-means clustering, and candidate component analysis identify degraded and structural regions, which are color-coded to form a three-channel SDM. ADPG also generates 53-dimensional global degradation metadata}{figure.caption.2}{}}
\newlabel{fig:2@cref}{{[figure][2][]2}{[1][3][]4}{}{}{}}
\newlabel{fig:3}{{3}{4}{CoDAR-Net architecture and key modules. (a) MVFE adapts the frozen SAM encoder; four SDM encoder stages and 53-dimensional metadata support condition-guided decoding. (b) The dual-adapter Transformer block introduces Space and MLP Adapters into the attention and MLP paths, respectively. (c) DSRM combines global residual, local detail, and bounded color correction branches. Snowflakes and flames indicate frozen and trainable modules. Loss terms are defined in Sec.~\ref {sec:3.5}}{figure.caption.4}{}}
\newlabel{fig:3@cref}{{[figure][3][]3}{[1][3][]4}{}{}{}}
\newlabel{eq:3}{{2}{4}{\texorpdfstring {\hskip -1em.~}{}Multilevel visual encoding and SDM-guided fusion}{equation.2}{}}
\newlabel{eq:3@cref}{{[equation][2][]2}{[1][4][]4}{}{}{}}
\newlabel{eq:4}{{3}{4}{\texorpdfstring {\hskip -1em.~}{}Multilevel visual encoding and SDM-guided fusion}{equation.3}{}}
\newlabel{eq:4@cref}{{[equation][3][]3}{[1][4][]4}{}{}{}}
\newlabel{eq:6}{{4}{5}{\texorpdfstring {\hskip -1em.~}{}Multilevel visual encoding and SDM-guided fusion}{equation.4}{}}
\newlabel{eq:6@cref}{{[equation][4][]4}{[1][5][]5}{}{}{}}
\newlabel{eq:7}{{5}{5}{\texorpdfstring {\hskip -1em.~}{}Multilevel visual encoding and SDM-guided fusion}{equation.5}{}}
\newlabel{eq:7@cref}{{[equation][5][]5}{[1][5][]5}{}{}{}}
\newlabel{sec:3.4}{{3.4}{5}{\texorpdfstring {\hskip -1em.~}{}Global and local residual restoration and color correction}{subsection.3.4}{}}
\newlabel{sec:3.4@cref}{{[subsection][4][3]3.4}{[1][5][]5}{}{}{}}
\newlabel{eq:10}{{6}{5}{\texorpdfstring {\hskip -1em.~}{}Global and local residual restoration and color correction}{equation.6}{}}
\newlabel{eq:10@cref}{{[equation][6][]6}{[1][5][]5}{}{}{}}
\newlabel{eq:11}{{7}{5}{\texorpdfstring {\hskip -1em.~}{}Global and local residual restoration and color correction}{equation.7}{}}
\newlabel{eq:11@cref}{{[equation][7][]7}{[1][5][]5}{}{}{}}
\newlabel{eq:12}{{8}{5}{\texorpdfstring {\hskip -1em.~}{}Global and local residual restoration and color correction}{equation.8}{}}
\newlabel{eq:12@cref}{{[equation][8][]8}{[1][5][]5}{}{}{}}
\newlabel{sec:3.5}{{3.5}{5}{\texorpdfstring {\hskip -1em.~}{}Composite loss and training strategy}{subsection.3.5}{}}
\newlabel{sec:3.5@cref}{{[subsection][5][3]3.5}{[1][5][]5}{}{}{}}
\newlabel{eq:13}{{9}{5}{\texorpdfstring {\hskip -1em.~}{}Composite loss and training strategy}{equation.9}{}}
\newlabel{eq:13@cref}{{[equation][9][]9}{[1][5][]5}{}{}{}}
\newlabel{eq:14}{{10}{5}{\texorpdfstring {\hskip -1em.~}{}Composite loss and training strategy}{equation.10}{}}
\newlabel{eq:14@cref}{{[equation][10][]10}{[1][5][]5}{}{}{}}
\newlabel{eq:15}{{11}{5}{\texorpdfstring {\hskip -1em.~}{}Composite loss and training strategy}{equation.11}{}}
\newlabel{eq:15@cref}{{[equation][11][]11}{[1][5][]5}{}{}{}}
\newlabel{sec:4}{{4}{5}{\texorpdfstring {\hskip -1em.~}{}Experiments}{section.4}{}}
\newlabel{sec:4@cref}{{[section][4][]4}{[1][5][]5}{}{}{}}
\newlabel{sec:4.1}{{4.1}{5}{\texorpdfstring {\hskip -1em.~}{}Datasets and paired data construction}{subsection.4.1}{}}
\newlabel{sec:4.1@cref}{{[subsection][1][4]4.1}{[1][5][]5}{}{}{}}
\newlabel{fig:4}{{4}{6}{Restoration results on (a) EyeQ, (b) DeepDRiD, and (c) ODIR. Each group shows, from left to right, the degraded input, restoration results of the compared methods, and the original high-quality image}{figure.caption.5}{}}
\newlabel{fig:4@cref}{{[figure][4][]4}{[1][5][]6}{}{}{}}
\newlabel{tab:2}{{2}{6}{Dataset splits and tasks. Training, validation, and test sizes count original images before synthetic degradation}{table.caption.6}{}}
\newlabel{tab:2@cref}{{[table][2][]2}{[1][6][]6}{}{}{}}
\newlabel{sec:4.2}{{4.2}{6}{\texorpdfstring {\hskip -1em.~}{}Implementation details}{subsection.4.2}{}}
\newlabel{sec:4.2@cref}{{[subsection][2][4]4.2}{[1][6][]6}{}{}{}}
\newlabel{sec:4.3}{{4.3}{6}{\texorpdfstring {\hskip -1em.~}{}Comparison with state-of-the-art methods}{subsection.4.3}{}}
\newlabel{sec:4.3@cref}{{[subsection][3][4]4.3}{[1][6][]6}{}{}{}}
\newlabel{tab:3}{{3}{6}{Quantitative comparison on the EyeQ, DeepDRiD, and ODIR test sets. Higher PSNR (dB) and SSIM and lower NIQE are better. Bold indicates the best result for each metric}{table.caption.7}{}}
\newlabel{tab:3@cref}{{[table][3][]3}{[1][6][]6}{}{}{}}
\newlabel{tab:4}{{4}{7}{Vessel prediction consistency on the DeepDRiD test set. Reference masks are predictions on the original images from the same U-Net \cite {ref46}, trained on DRIVE \cite {ref47}}{table.caption.8}{}}
\newlabel{tab:4@cref}{{[table][4][]4}{[1][6][]7}{}{}{}}
\newlabel{fig:5}{{5}{7}{Vessel segmentation results on DeepDRiD using the same U-Net for all methods. Reference masks are its predictions on the original images}{figure.caption.9}{}}
\newlabel{fig:5@cref}{{[figure][5][]5}{[1][6][]7}{}{}{}}
\newlabel{tab:5}{{5}{8}{Effect of enhancement methods on downstream DR grading. ResNet-50 is trained on EyeQ and tested on DeepDRiD}{table.caption.10}{}}
\newlabel{tab:5@cref}{{[table][5][]5}{[1][7][]8}{}{}{}}
\newlabel{sec:4.4}{{4.4}{8}{\texorpdfstring {\hskip -1em.~}{}Ablation studies}{subsection.4.4}{}}
\newlabel{sec:4.4@cref}{{[subsection][4][4]4.4}{[1][8][]8}{}{}{}}
\newlabel{tab:6}{{6}{8}{Loss function ablation on EyeQ}{table.caption.11}{}}
\newlabel{tab:6@cref}{{[table][6][]6}{[1][8][]8}{}{}{}}
\newlabel{tab:7}{{7}{8}{SDM conditioning ablation}{table.caption.12}{}}
\newlabel{tab:7@cref}{{[table][7][]7}{[1][8][]8}{}{}{}}
\newlabel{fig:6}{{6}{8}{Restoration and segmentation results on ODIR with conditioning inputs ${C}_{\mathrm {deg}}$, ${C}_{\mathrm {str}}$, and ${C}_{\mathrm {SDM}}$}{figure.caption.13}{}}
\newlabel{fig:6@cref}{{[figure][6][]6}{[1][8][]8}{}{}{}}
\newlabel{tab:8}{{8}{8}{Ablation of visual backbones and adapter training strategies on EyeQ. \ensuremath {\checkmark } indicates that both the Space Adapter and MLP Adapter are enabled}{table.caption.14}{}}
\newlabel{tab:8@cref}{{[table][8][]8}{[1][8][]8}{}{}{}}
\newlabel{sec:5}{{5}{8}{\texorpdfstring {\hskip -1em.~}{}Conclusion}{section.5}{}}
\newlabel{sec:5@cref}{{[section][5][]5}{[1][8][]8}{}{}{}}
\bibcite{ref01}{{1}{2016}{{Besenczi et~al.}}{{Besenczi, T{\'{o}}th, and Hajdu}}}
\bibcite{ref12}{{2}{2022}{{Chen et~al.}}{{Chen, Ge, Tong, Wang, Song, Wang, and Luo}}}
\bibcite{ref24}{{3}{2024}{{Chen et~al.}}{{Chen, Li, and Zhang}}}
\bibcite{ref18}{{4}{2018}{{Cheng et~al.}}{{Cheng, Li, Gu, Fu, Wong, and Liu}}}
\bibcite{ref21}{{5}{2021}{{Cheng et~al.}}{{Cheng, Lin, Huang, Lyu, and Tang}}}
\bibcite{ref22}{{6}{2022}{{Deng et~al.}}{{Deng, Cai, Chen, Gong, Bao, Yao, Fang, Yang, Zhang, and Ma}}}
\bibcite{ref32}{{7}{2024}{{Ding et~al.}}{{Ding, Gong, Shi, Huang, Xu, and Yang}}}
\bibcite{ref44}{{8}{2025{}}{{Dong et~al.}}{{Dong, Vasa, Zhu, Qiu, Chen, Su, Xiong, Yang, Chen, and Wang}}}
\bibcite{ref26}{{9}{2025{}}{{Dong et~al.}}{{Dong, Zhu, Li, Sun, Su, Dumitrascu, and Wang}}}
\bibcite{ref48}{{10}{2021}{{Dosovitskiy et~al.}}{{Dosovitskiy, Beyer, Kolesnikov, Weissenborn, Zhai, Unterthiner, Dehghani, Minderer, Heigold, Gelly, Uszkoreit, and Houlsby}}}
\bibcite{ref47}{{11}{n.d.}{{DRIVE}}{{}}}
\bibcite{ref36}{{12}{1998}{{Frangi et~al.}}{{Frangi, Niessen, Vincken, and Viergever}}}
\bibcite{ref39}{{13}{2019}{{Fu et~al.}}{{Fu, Wang, Shen, Cui, Xu, Liu, and Shao}}}
\bibcite{ref14}{{14}{2016}{{Fu et~al.}}{{Fu, Zeng, Huang, Zhang, and Ding}}}
\bibcite{ref05}{{15}{2024}{{Gon{\c {c}}alves et~al.}}{{Gon{\c {c}}alves, Nakayama, Ferraz, Faber, Korot, Malerbi, Regatieri, Maia, Celi, Keane, and Belfort}}}
\bibcite{ref19}{{16}{2014}{{Goodfellow et~al.}}{{Goodfellow, Pouget-Abadie, Mirza, Xu, Warde-Farley, Ozair, Courville, and Bengio}}}
\bibcite{ref03}{{17}{2016}{{Gulshan et~al.}}{{Gulshan, Peng, Coram, Stumpe, Wu, Narayanaswamy, Venugopalan, Widner, Madams, Cuadros, Kim, Raman, Nelson, Mega, and Webster}}}
\bibcite{ref34}{{18}{2024}{{Guo et~al.}}{{Guo, Xu, Tompkins, Pagnucco, and Song}}}
\bibcite{ref33}{{19}{2026}{{Han et~al.}}{{Han, Hu, Ding, Liu, Hao, and Kwong}}}
\bibcite{ref17}{{20}{2013}{{He et~al.}}{{He, Sun, and Tang}}}
\bibcite{ref37}{{21}{2016}{{He et~al.}}{{He, Zhang, Ren, and Sun}}}
\bibcite{ref23}{{22}{2020}{{Ho et~al.}}{{Ho, Jain, and Abbeel}}}
\bibcite{ref35}{{23}{2024}{{Kim et~al.}}{{Kim, Chung, Park, Chung, Yi, and Ye}}}
\bibcite{ref11}{{24}{2023}{{Kirillov et~al.}}{{Kirillov, Mintun, Ravi, Mao, Rolland, Gustafson, Xiao, Whitehead, Berg, Lo, Dollar, and Girshick}}}
\bibcite{li2022airnet}{{25}{2022{}}{{Li et~al.}}{{Li, Liu, Hu, Wu, Lv, and Peng}}}
\bibcite{ref27}{{26}{2022{}}{{Li et~al.}}{{Li, Liu, Fu, Shu, Zhao, Luo, Hu, and Liu}}}
\bibcite{ref42}{{27}{2022{}}{{Li et~al.}}{{Li, Liu, Hu, Fu, Zhao, Miao, and Liu}}}
\bibcite{ref43}{{28}{2023}{{Li et~al.}}{{Li, Liu, Fu, Xu, Shu, Niu, Hu, and Liu}}}
\bibcite{ref07}{{29}{2023}{{Liu and Huang}}{{}}}
\bibcite{ref28}{{30}{2022{}}{{Liu et~al.}}{{Liu, Li, Fu, Xiao, Gao, Hu, and Liu}}}
\bibcite{ref41}{{31}{2022{}}{{Liu et~al.}}{{Liu, Wang, Wu, Dai, Fang, Yan, Son, Tang, Li, Gao, Galdran, Poorneshwaran, Liu, Wang, Chen, Porwal, Wei~Tan, Yang, Dai, Song, Chen, Li, Jia, Shen, Sheng, and Zhang}}}
\bibcite{ref20}{{32}{2021}{{Ma et~al.}}{{Ma, Liu, Liu, Fu, Hu, Cheng, Qi, Wu, Zhang, and Zhao}}}
\bibcite{ref15}{{33}{2011}{{Ng and Wang}}{{}}}
\bibcite{ref40}{{34}{2019}{{Peking University}}{{}}}
\bibcite{ref38}{{35}{2018}{{Perez et~al.}}{{Perez, Strub, de~Vries, Dumoulin, and Courville}}}
\bibcite{potlapalli2023promptir}{{36}{2023}{{Potlapalli et~al.}}{{Potlapalli, Zamir, Khan, and Khan}}}
\bibcite{ref31}{{37}{2023}{{Qi et~al.}}{{Qi, He, Qi, Zhang, and Yang}}}
\bibcite{ref46}{{38}{2015}{{Ronneberger et~al.}}{{Ronneberger, Fischer, and Brox}}}
\bibcite{ref02}{{39}{2020}{{Sengupta et~al.}}{{Sengupta, Singh, Leopold, Gulati, and Lakshminarayanan}}}
\bibcite{ref13}{{40}{2013}{{Setiawan et~al.}}{{Setiawan, Mengko, Santoso, and Suksmono}}}
\bibcite{ref25}{{41}{2021}{{Shen et~al.}}{{Shen, Fu, Shen, and Shao}}}
\bibcite{ref04}{{42}{2017}{{Ting et~al.}}{{Ting, Cheung, Lim, Tan, Quang, Gan, et~al.}}}
\bibcite{ref45}{{43}{2025}{{Vasa et~al.}}{{Vasa, Qiu, Zhu, Xiong, Dumitrascu, and Wang}}}
\bibcite{ref06}{{44}{2021}{{Wang et~al.}}{{Wang, Li, and Yang}}}
\bibcite{ref16}{{45}{2014}{{Wang and Ng}}{{}}}
\bibcite{wu2025medicalsam}{{46}{2025}{{Wu et~al.}}{{Wu, Wang, Hong, Ji, Fu, Xu, Xu, and Jin}}}
\bibcite{ref30}{{47}{2022}{{Xia et~al.}}{{Xia, Pan, Song, Li, and Huang}}}
\bibcite{ref08}{{48}{2023{}}{{Yang et~al.}}{{Yang, Zhao, Cao, Liu, Wang, and Li}}}
\bibcite{yang2023aim}{{49}{2023{}}{{Yang et~al.}}{{Yang, Zhu, Xie, Zhang, Chen, and Li}}}
\bibcite{zamir2022restormer}{{50}{2022}{{Zamir et~al.}}{{Zamir, Arora, Khan, Hayat, Khan, and Yang}}}
\bibcite{ref10}{{51}{2024}{{Zhang et~al.}}{{Zhang, Webers, and Berendschot}}}
\bibcite{ref29}{{52}{2021}{{Zhu et~al.}}{{Zhu, Su, Lu, Li, Wang, and Dai}}}
\newlabel{app:datasets}{{A}{1}{\texorpdfstring {\hskip -1em.~}{}Datasets and Evaluation Protocols}{section*.17}{}}
\newlabel{app:datasets@cref}{{[section][1][]A}{[1][1][]1}{}{}{}}
\newlabel{tab:app:training}{{1}{1}{Training configurations for downstream models. The DR classifier is trained on EyeQ and tested on DeepDRiD. U-Net uses an 18/2 training/validation split of the DRIVE training set}{table.caption.21}{}}
\newlabel{tab:app:training@cref}{{[table][1][]1}{[1][1][]1}{}{}{}}
\newlabel{app:implementation}{{B}{1}{\texorpdfstring {\hskip -1em.~}{}Implementation Details}{section*.22}{}}
\newlabel{app:implementation@cref}{{[section][2][]B}{[1][1][]1}{}{}{}}
\newlabel{tab:app:thresholds}{{2}{2}{Main thresholds for ADPG degradation candidate selection}{table.caption.24}{}}
\newlabel{tab:app:thresholds@cref}{{[table][2][]2}{[1][2][]2}{}{}{}}
\newlabel{eq:app:smoothing}{{1}{2}{\texorpdfstring {\hskip -1em.~}{}Pixel-weight construction}{equation*.28}{}}
\newlabel{eq:app:smoothing@cref}{{[equation][1][]1}{[1][2][]2}{}{}{}}
\newlabel{eq:app:proposal}{{2}{2}{\texorpdfstring {\hskip -1em.~}{}Pixel-weight construction}{equation*.29}{}}
\newlabel{eq:app:proposal@cref}{{[equation][2][]2}{[1][2][]2}{}{}{}}
\newlabel{eq:app:weights}{{3}{2}{\texorpdfstring {\hskip -1em.~}{}Pixel-weight construction}{equation*.30}{}}
\newlabel{eq:app:weights@cref}{{[equation][3][]3}{[1][2][]2}{}{}{}}
\newlabel{app:synthetic}{{C}{3}{\texorpdfstring {\hskip -1em.~}{}Synthetic Degradation Experiments}{section*.31}{}}
\newlabel{app:synthetic@cref}{{[section][3][]C}{[1][3][]3}{}{}{}}
\newlabel{tab:app:single}{{3}{3}{Quantitative comparison for individual synthetic degradations on DeepDRiD. Higher PSNR (dB) and SSIM and lower LPIPS are better. Bold indicates the best result in each column}{table.caption.32}{}}
\newlabel{tab:app:single@cref}{{[table][3][]3}{[1][3][]3}{}{}{}}
\newlabel{tab:app:combined}{{4}{3}{Quantitative comparison for combined synthetic degradations on DeepDRiD. A plus sign denotes a degradation combination; All three combines illumination, spots, and blur. Metric directions follow \Cref {tab:app:single}. Bold indicates the best result in each column}{table.caption.33}{}}
\newlabel{tab:app:combined@cref}{{[table][4][]4}{[1][3][]3}{}{}{}}
\newlabel{fig:app:degradations}{{1}{4}{Restoration under individual and combined synthetic degradations on DeepDRiD. Rows correspond to degradation settings; columns show the degraded input and restoration results, with CoDAR-Net in the rightmost column. All methods process the same input}{figure.caption.34}{}}
\newlabel{fig:app:degradations@cref}{{[figure][1][]1}{[1][4][]4}{}{}{}}
\newlabel{app:complexity}{{D}{4}{\texorpdfstring {\hskip -1em.~}{}Model Complexity and Inference Cost}{section*.35}{}}
\newlabel{app:complexity@cref}{{[section][4][]D}{[1][4][]4}{}{}{}}
\newlabel{tab:app:complexity}{{5}{4}{Parameters, FLOPs, and inference latency. For CoDAR-Net, parameters include only trainable parameters; FLOPs and latency exclude the forward pass of the frozen SAM encoder and ADPG preprocessing}{table.caption.36}{}}
\newlabel{tab:app:complexity@cref}{{[table][5][]5}{[1][4][]4}{}{}{}}
\newlabel{app:branches}{{E}{5}{\texorpdfstring {\hskip -1em.~}{}DSRM Branch Configuration Ablation}{section*.37}{}}
\newlabel{app:branches@cref}{{[section][5][]E}{[1][5][]5}{}{}{}}
\newlabel{tab:app:branches}{{6}{5}{DSRM branch configuration ablation on the EyeQ test set. Global, Local, and Color denote the global residual, local detail, and color correction branches; Full uses all three. Bold indicates the best results}{table.caption.38}{}}
\newlabel{tab:app:branches@cref}{{[table][6][]6}{[1][5][]5}{}{}{}}
\newlabel{fig:app:branches}{{2}{5}{Restoration results, Grad-CAM heatmaps, and vessel predictions for DSRM branch configurations on EyeQ. Rows show fundus images, heatmaps, and vessel predictions, respectively. Red/yellow indicates higher relative contribution and blue/purple indicates lower contribution. Red boxes mark corresponding regions and their enlarged views. Global, Local, Color, and Full are defined in \Cref {tab:app:branches}. The leftmost and rightmost columns show the degraded input and original high-quality image, respectively}{figure.caption.39}{}}
\newlabel{fig:app:branches@cref}{{[figure][2][]2}{[1][5][]5}{}{}{}}
}{}%
  }{}%
}
\makeatother

\definecolor{cvprblue}{rgb}{0.21,0.49,0.74}
\usepackage[pagebackref,breaklinks,colorlinks,allcolors=cvprblue]{hyperref}
\def\confName{CVPR}
\def\confYear{2027}
\title{Collaborative Degradation Removal and Anatomical Preservation for Fundus Image Restoration}
\author{Fan Wu$^{1}$ \quad Qingshan Hou$^{1,*}$ \quad Min Xue$^{1}$\\
Peiyun Xue$^{1}$ \quad Xuhui Huang$^{1,*}$ \quad Huazhu Fu$^{2}$\\[0.5em]
{\small $^{1}$ College of Electronic Information Engineering, Taiyuan University of Technology, China}\\
{\small $^{2}$ Agency for Science, Technology and Research (A*STAR), Singapore}}
\begin{document}
\maketitle
\begin{abstract}
Fundus images are essential for clinical screening of major ocular diseases and assessment of retinal vascular health. Restoring low-quality fundus images requires removing complex degradations while preserving fine anatomical structures. The spatial overlap between degradation and tissue makes these objectives difficult to balance. We propose CoDAR-Net, a collaborative degradation- and anatomy-aware restoration network for fundus images. To provide coarse spatial priors for degraded regions and key structures, the Anatomy-Degradation Prior Generation (ADPG) module constructs a Structure and Degradation Map (SDM) through clustering and geometric analysis. Building on these priors, the Multi-level Visual Feature Encoder (MVFE) adapts boundary representations from a pretrained foundation model to facilitate restoration. Finally, the Decoupled Synergistic Restoration Module (DSRM) is designed to jointly restore global luminance, local details, and color, thereby mitigating the risk of local overexposure and structural distortion. On EyeQ, DeepDRiD, and ODIR, CoDAR-Net achieves the highest PSNR and lowest NIQE among the compared methods. Downstream evaluations further indicate that it improves image quality while helping preserve fine vessel branches and topological continuity, thus facilitating more reliable automated screening and ultimately conserving medical resources.
\end{abstract}

\section{Introduction}\label{sec:1}

Fundus images are essential for screening and diagnosis of diabetic retinopathy, glaucoma, and age-related macular degeneration \cite{ref01,ref02,ref03,ref04}. However, physiological and optical factors, including uneven illumination and pupil constriction, can severely degrade clinical images \cite{ref05}. Insufficient illumination, local spots, hole-like artifacts, halos, and blur may coexist in a single image \cite{ref06}, obscuring fine vessels and lesions.
Fundus degradation varies spatially. A single image often contains normal tissue, localized artifacts, and regions of varying severity. Therefore, different regions need different levels of restoration. Underilluminated regions require illumination correction to restore visibility, artifacts require suppression of abnormal responses, and vessels and lesions require preservation of their genuine morphology. Uniform enhancement often overcorrects normal tissue while under-restoring severe degradation. This limitation is exacerbated when artifacts and anatomical structures share similar intensity or edges, causing models to fail to distinguish which signals to suppress and which details to preserve.

\begin{figure}[!htb]
\centering
\includegraphics[draft=false,scale=1,keepaspectratio,width=\linewidth]{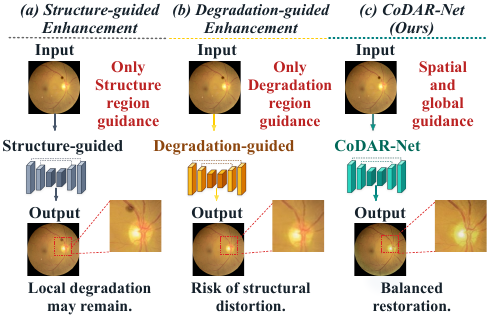}
\caption{Restoration difficulties and the guidance used by CoDAR-Net. (a) Structural guidance alone may leave local degradation unresolved. (b) Degradation guidance without sufficient structural constraints may distort anatomical details. (c) CoDAR-Net combines spatial priors and global degradation metadata to guide regional restoration and structural preservation.}
\label{fig:1}
\end{figure}

When a halo overlaps vessels, increasing local contrast may strengthen both vessel signals and artifact boundaries, whereas smoothing the artifact may suppress fine branches. This trade-off highlights two limitations: structure-guided enhancement may leave local degradation unresolved (\Cref{fig:1}(a)), while degradation-guided enhancement without adequate anatomical constraints may alter vessel morphology or tissue boundaries (\Cref{fig:1}(b)). Such structural distortions may compromise the cues used in downstream vessel segmentation and diabetic retinopathy grading. Restoration should therefore suppress degradation while preserving the anatomical and pathological features relevant to these tasks~\cite{ref10}.

To address this challenge, we propose CoDAR-Net, a collaborative degradation- and anatomy-aware restoration network for fundus images (\Cref{fig:1}(c)). To guide regional correction and structural protection, the Anatomy-Degradation Prior Generation (ADPG) module constructs a Structure and Degradation Map (SDM) and extracts global degradation metadata. The Multi-level Visual Feature Encoder (MVFE) complements these priors with fine-grained visual representations of anatomical boundaries. Condition-guided fusion and decoding integrate this information, enabling the Decoupled Synergistic Restoration Module (DSRM) to coordinate global illumination restoration, local detail recovery, and color correction while limiting unintended structural changes. Our main contributions are as follows:

\begin{itemize}
\item To tackle the spatial overlap between degradation and anatomy, which implicit restoration struggles to disentangle, the ADPG module is specifically introduced. It constructs an SDM that jointly encodes degraded regions and key anatomical structures, providing explicit spatial priors for regional restoration and structural preservation.
\item To adapt general pretrained representations to fundus restoration, we develop MVFE with lightweight dual adapters in a frozen SAM backbone, enabling task-specific adaptation of its pretrained structural representations.
\item To balance the different requirements of global illumination correction and local detail recovery, the DSRM is designed to coordinate global residual, local detail, and bounded color correction branches, thereby jointly restoring images while limiting local overenhancement and color shifts.
\item On EyeQ, DeepDRiD, and ODIR, CoDAR-Net achieves the highest PSNR and lowest NIQE among the compared methods. Vessel prediction consistency and diabetic retinopathy (DR) grading experiments further demonstrate its utility for downstream analysis.
\end{itemize}

\section{Related work}\label{sec:2}

\subsection{Fundus image enhancement and restoration}\label{sec:2.1}

\textbf{Handcrafted-prior methods.} CLAHE improves contrast by expanding the local dynamic range. Setiawan et al. \cite{ref13} apply it to the green channel to enhance color retinal images. Fu et al. \cite{ref14}, Ng et al. \cite{ref15}, and Wang et al. \cite{ref16} formulate variational or nonlocal total variation models based on Retinex theory, separating reflectance and illumination through alternating minimization for illumination correction. Inspired by guided image filtering (GIF) \cite{ref17}, SGRIF \cite{ref18} preserves edges while improving contrast in cataract-affected fundus images. These methods, however, rely on handcrafted priors and image statistics, making them sensitive to distribution shifts and limiting their adaptability to real low-quality images.

\textbf{Deep learning methods.} Various restoration models have been developed within the generative adversarial network (GAN) framework \cite{ref19}. StillGAN \cite{ref20} combines structural and illumination constraints for medical image enhancement using unpaired data. I-SECRET \cite{ref21} improves restoration through semi-supervised contrastive constraints and importance-guided learning. With advances in vision transformers \cite{zamir2022restormer}, RFormer \cite{ref22} combines Transformer-based feature modeling with adversarial learning for real fundus image restoration. Diffusion models, including DDPM-based generative frameworks \cite{ref23}, have also been applied to fundus restoration. For example, MWRD \cite{ref24} combines Mamba state-space modeling, wavelet features, and reverse diffusion to restore fundus images through multifrequency representations and iterative denoising.

\subsection{Structure-aware fundus image enhancement}\label{sec:2.2}

Structure-aware fundus enhancement introduces anatomy-related semantic priors, high-frequency structural cues, or vessel morphology constraints to preserve key tissue structures while improving image quality.

\textbf{Semantic and segmentation priors.} Cofe-Net \cite{ref25} introduces semantic information to help preserve key tissue structures. TPOT \cite{ref26}, proposed by Dong et al., further uses vessel probability maps from a pretrained segmentation network to impose topology-preserving constraints, reducing vessel distortion during enhancement. Their effectiveness depends on the reliability of segmentation representations on degraded images. ESDiff \cite{ref07} jointly addresses image enhancement and vessel segmentation, while Yang et al. \cite{ref08} combine artifact reduction with structure retention.

\textbf{High-frequency structural cues and vessel morphology.} SCR-Net \cite{ref27} uses high-frequency structural consistency constraints to restore cataract-affected fundus images. PCE-Net \cite{ref28} employs a Laplacian pyramid to provide multiscale high-frequency structural information. To handle thin, tortuous tubular structures, MSANet draws on deformable convolution and attention mechanisms, including Deformable DETR \cite{ref29} and DAT \cite{ref30}, and on dynamic snake convolution for tubular structure segmentation (DSCNet \cite{ref31}). It introduces snake attention (SA) and masked snake attention (MSA) modules \cite{ref32}.

\subsection{Degradation-aware fundus image enhancement}\label{sec:2.3}

Degradation-aware methods adapt restoration responses to input images through degradation modeling and representation learning \cite{li2022airnet,potlapalli2023promptir}.
Han et al. \cite{ref33} propose MFR-Net, a frequency-prompt-guided network for fundus restoration under multiple degradations. It extracts frequency-domain features of different degradation components and injects them into the restoration backbone through prompt generation and interaction modules to handle complex degradations. MDA-Net \cite{ref34} learns degradation representations for fundus enhancement. FD3 \cite{ref35} uses a synthetic forward degradation process and diffusion bridges to model restoration from degraded to high-quality images.
However, degradation-aware methods may fail to identify tissue boundaries that must be preserved in overlapping regions. Anatomical priors are therefore still needed to coordinate degradation removal and structural preservation.

\section{Method}\label{sec:3}

\subsection{Problem formulation and overview}\label{sec:3.1}

CoDAR-Net restores luminance, color, and local texture while preserving anatomical structures. Let ${I}_{l}\in {\mathbb{R}}^{3\times H\times W}$ denote a low-quality image, where $H$ and $W$ are its height and width, and let ${I}_{h}$ denote its corresponding high-quality reference. Preprocessing produces a spatial prior ${C}_{\mathrm{SDM}}$ describing regional attributes and global metadata $z$ summarizing luminance, color, blur, and structure. Restoration is formulated as:
\begin{equation}
{\hat{I}}_{h}={F}_{\theta }\left( {I}_{l},{C}_{\mathrm{SDM}},z,{M}_{f}\right),
\label{eq:1}
\end{equation}
where ${M}_{f}$ denotes the fundus field-of-view mask, and ${F}_{\theta }$ denotes CoDAR-Net. The network comprises five components: ADPG, MVFE, an SDM condition encoder, a multiscale feature fusion decoder, and DSRM.

\subsection{Structure and degradation map construction}\label{sec:3.2}

\begin{figure}[!b]
\centering
\includegraphics[draft=false,width=\columnwidth]{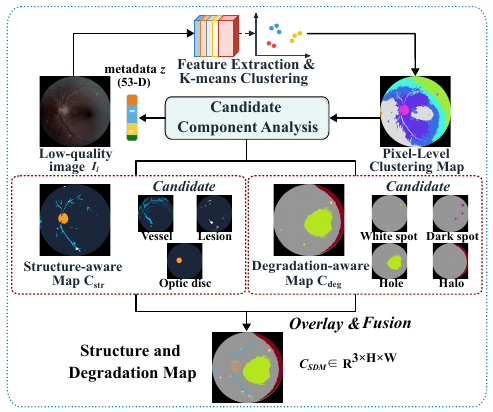}
\caption{ADPG pipeline. Feature extraction, K-means clustering, and candidate component analysis identify degraded and structural regions, which are color-coded to form a three-channel SDM. ADPG also generates 53-dimensional global degradation metadata.}
\label{fig:2}
\end{figure}

Anatomy-Degradation Prior Generation uses candidate component analysis to extract coarse spatial responses of potential degradations and anatomical structures from low-quality images. The ADPG pipeline is shown in \Cref{fig:2}.

\begin{table}[!htb]
\centering
\caption{Channel names and types. The three-channel color-coded SDM is concatenated with nine single-channel region masks to form a 12-channel spatial conditioning input. The masks cover normal regions, four degradation types, three anatomical structures, and structural edges.}
\label{tab:1}
\footnotesize
\setlength{\tabcolsep}{2.5pt}
\begin{tabularx}{\linewidth}{@{}>{\raggedright\arraybackslash}p{.32\linewidth}>{\raggedright\arraybackslash}Xc@{}}
\toprule
Prior type & Channel name & Symbol \\
\midrule
Color coding & RGB color coding & ${C}_{\mathrm{SDM}}$ \\
Normal region & Normal fundus region & ${S}_{0}$ \\
Degraded region & White spot & ${S}_{1}$ \\
Degraded region & Dark spot & ${S}_{2}$ \\
Degraded region & Hole & ${S}_{3}$ \\
Degraded region & Halo & ${S}_{4}$ \\
Anatomical structure & Vessel & ${S}_{5}$ \\
Anatomical structure & Optic disc & ${S}_{6}$ \\
Anatomical structure & Lesion & ${S}_{7}$ \\
Structural edge & Anatomical boundary & ${S}_{8}$ \\
\bottomrule
\end{tabularx}
\end{table}

ADPG extracts features from the input image, performs K-means clustering, and extracts candidate components from the pixel-wise label map. For each candidate component, ADPG computes luminance, area, shape, boundary gradients, skeleton density, and spatial position, and assigns region categories using predefined rules. Locally bright responses, locally dark responses, extensive dark responses, and ring-shaped or arc-shaped gradients correspond to candidate white spots, dark spots, holes, and halos, respectively.

ADPG also labels candidate anatomical regions using their geometric and structural properties. Components with strong vessel responses, elongated shapes, and high skeleton density are labeled as candidate vessel regions \cite{ref36}. Bright, compact components with moderate areas and central spatial bias are labeled as candidate optic disc regions. Compact components with abnormal local responses that do not satisfy either set of criteria are assigned to candidate lesion regions. We extract structural boundary masks from the candidate vessel, optic disc, and lesion masks using morphological gradients. These boundaries form a structural edge mask for guiding local detail restoration and spatially weighting the gradient and detail losses. We then overlay the boundaries with the color-coded candidate regions to construct the SDM.

Nine region masks $\mathrm{S}={\mathrm{Concat}}_{c}\left( {S}_{0},{S}_{1},\ldots ,{S}_{8}\right)$ are decoded from the color-coded three-channel SDM and concatenated along the channel dimension to obtain $R={\mathrm{Concat}}_{c}\left( {C}_{\mathrm{SDM}},\mathrm{S}\right)\in {\mathbb{R}}^{12\times H\times W}.$ Here, ${C}_{\mathrm{SDM}}\in {\mathbb{R}}^{3\times H\times W}$ and $\mathrm{S}\in {\mathbb{R}}^{9\times H\times W}$. Region categories are listed in \Cref{tab:1}. The color coding and binary masks jointly distinguish degradations to be corrected from structures to be preserved. ADPG also generates 53-dimensional metadata $z$, summarizing blur, illumination, color, and the areas and counts of structural and degradation components for deep feature modulation and global color correction.

\begin{figure*}[!t]
\centering
\includegraphics[draft=false,scale=1,keepaspectratio,width=\textwidth]{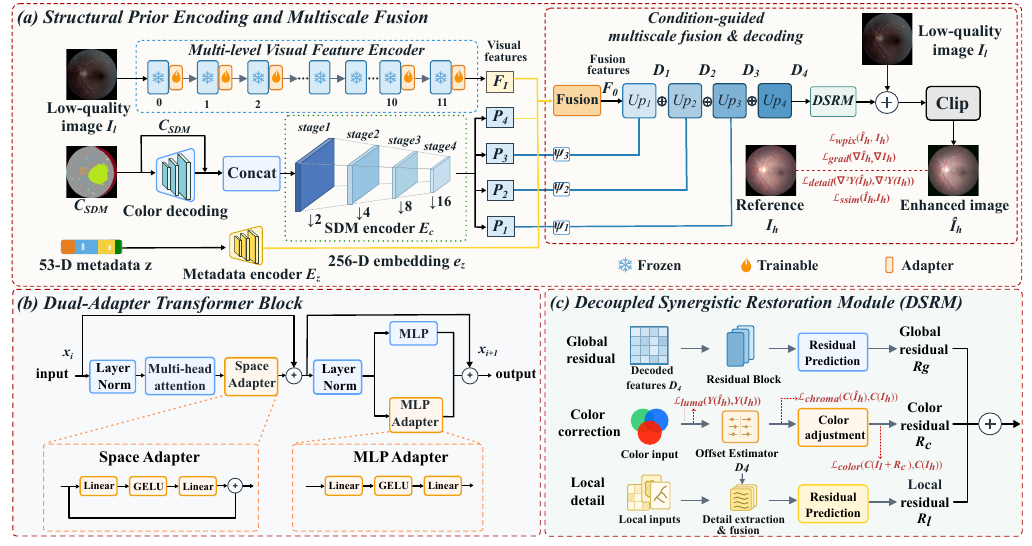}
\caption{CoDAR-Net architecture and key modules. (a) MVFE adapts the frozen SAM encoder; four SDM encoder stages and 53-dimensional metadata support condition-guided decoding. (b) The dual-adapter Transformer block introduces Space and MLP Adapters into the attention and MLP paths, respectively. (c) DSRM combines global residual, local detail, and bounded color correction branches. Snowflakes and flames indicate frozen and trainable modules.}
\label{fig:3}
\end{figure*}

\subsection{Multi-level visual encoding and SDM-guided fusion}\label{sec:3.3}

\textbf{Multi-level visual feature encoding.} MVFE serves as the visual backbone of CoDAR-Net, extracting boundary, texture, and spatial structure information from the input image as ${F}_{I}={E}_{\mathrm{MVFE}}({I}_{l})$. Here, ${E}_{\mathrm{MVFE}}$ denotes the Multi-level Visual Feature Encoder, and ${F}_{I}$ denotes visual features. For a 1024 \ensuremath{\times} 1024 input, the output feature map has a spatial resolution of 64 \ensuremath{\times} 64.

As shown in \Cref{fig:3}(a), MVFE adapts the pretrained visual representations of SAM \cite{ref11}, without using its prompt encoder or mask decoder. Following adapter-based adaptation \cite{ref12,yang2023aim,wu2025medicalsam}, dual adapters are inserted into Transformer blocks $\mathcal{K}_{\mathrm{adp}}=\{0,1,2,9,10,11\}$. Both adapters use a linear down-projection, GELU, and a zero-initialized linear up-projection (\Cref{fig:3}(b)). SAM is frozen, and only these adapters are trained within its image encoder. For the $i$-th frozen block $\mathcal{B}_i$,
$\Delta_i^{\mathrm{sp}}$ denotes the change in block output
induced by the serial Space Adapter, including its effect
on the subsequent MLP, while $\Delta_i^{\mathrm{mlp}}$
denotes the contribution of the parallel MLP Adapter.
The adaptation is summarized as:
\begin{equation}
{x}_{i+1}=\left\{ \begin{matrix}{\mathcal{B}}_{i}\left( {x}_{i}\right)+{\Delta }_{i}^{\mathrm{sp}}+\,{\Delta }_{i}^{\mathrm{mlp}}, & i\in {\mathcal{K}}_{\mathrm{adp}}, \\ {\mathcal{B}}_{i}\left( {x}_{i}\right), & i\notin {\mathcal{K}}_{\mathrm{adp}}.\end{matrix}\right.
\label{eq:3}
\end{equation}
\textbf{SDM condition encoding.} An independent convolutional encoder processes the 12-channel conditioning input $R$ through four downsampling stages and residual blocks to produce multiscale features \cite{ref37}:
\begin{equation}
\begin{gathered}
(P_1,P_2,P_3,P_4)=E_c(R),\\
P_k\in\mathbb R^{2^{k+4}\times\frac{H}{2^k}\times\frac{W}{2^k}},\quad k=1,\ldots,4.
\end{gathered}
\label{eq:4}
\end{equation}

\textbf{Feature fusion and decoding.} An encoder maps the 53-dimensional metadata $z$ to a 256-dimensional embedding. A sigmoid function produces channel weights for the conditioning and fused features \cite{ref38}. The embedding ${e}_{z}$ modulates the deep conditioning feature ${P}_{4}$, which is then fused with the visual features ${F}_{I}$:
\begin{equation}
{F}_{0}=\mathrm{Fuse}\left( \left[ {F}_{I};\mathrm{M}( {P}_{4},{e}_{z})\right]\right),
\label{eq:6}
\end{equation}
where $\mathrm{M}\left( \cdot \right)$ denotes channel modulation guided by ${e}_{z}$. Starting from $D_0=F_0$, four upsampling stages restore the input resolution, with the first three stages fusing SDM conditioning features at the corresponding scales:
\begin{equation}
\begin{gathered}{D}_{i}={\mathrm{Up}}_{i}\left( {D}_{i-1}\right)+{\psi }_{4-i}\left( {P}_{4-i}\right),i=1,2,3, \\ {D}_{4}={\mathrm{Up}}_{4}\left( {D}_{3}\right),\end{gathered}
\label{eq:7}
\end{equation}
where ${\psi }_{i}$ aligns conditioning feature channels through a 1 \ensuremath{\times} 1 convolution, normalization, and GELU; ${\mathrm{Up}}_{i}$ denotes bilinear upsampling followed by convolutional residual processing.

\subsection{Global and local residual restoration and color correction}\label{sec:3.4}

As shown in \Cref{fig:3}(c), DSRM uses shared decoded features to drive global residual, local detail, and bounded color correction branches, then combines their residuals to generate the restored image.

\textbf{Global residual branch.} The global residual predictor outputs ${\tilde{R}}_g\in\mathbb R^{3\times H\times W}$, which is decomposed into a luminance residual $L_g=\mathrm{Mean}_c(\tilde R_g)$ and a chrominance residual $C_g=\tilde R_g-\mathrm{Rep}_3(L_g)$. The global correction is
\begin{equation}
{R}_{g}={s}_{g}\left[ {\mathrm{Rep}}_{3}\left( {L}_{g}\right)+{\alpha }_{c}{C}_{g}\right],
\label{eq:10}
\end{equation}
where ${\mathrm{Mean}}_{c}\left( \cdot \right)\text{ and }{\mathrm{Rep}}_{3}\left( \cdot \right)$ denote channel averaging and replication of a single channel across three channels, respectively. The residual scaling factor ${s}_{g}$ controls correction magnitude, and ${\alpha }_{c}$ controls chrominance residual strength to limit color shifts during luminance correction.

\textbf{Local detail branch.} The local branch takes the low-quality image, high-pass features, and local prior masks as inputs. It predicts ${\tilde{R}}_{l}$ and decomposes it into ${L}_{l}={\mathrm{Mean}}_{c}\left( {\tilde{R}}_{l}\right)$ and ${C}_{l}={\tilde{R}}_{l}-{\mathrm{Rep}}_{3}\left( {L}_{l}\right)$. Lightweight convolutions produce luminance and chrominance gates ${G}_{l}$ and ${G}_{c}$, modulating the residual pixel-wise:
\begin{equation}
{R}_{l}={s}_{l}\left[ {G}_{l}\odot {\mathrm{Rep}}_{3}\left( {L}_{l}\right)+{\alpha }_{c}{G}_{c}\odot {C}_{l}\right],
\label{eq:11}
\end{equation}
where $\odot $ denotes element-wise multiplication. Setting ${s}_{l}<{s}_{g}$ limits the magnitude of local corrections and excessive sharpening.

\textbf{Bounded global color correction branch.} The color branch concatenates raw metadata $z$, pooled decoded features, and field-of-view color statistics to predict channel gains $\Delta g={\gamma }_{g}\odot \mathrm{tanh}\left( {r}_{g}\right)$ and biases $\Delta b={\gamma }_{b}\odot \mathrm{tanh}\left( {r}_{b}\right)$. Here, ${r}_{g},{r}_{b}$ are raw predictions, and ${\gamma }_{g},{\gamma }_{b}$ are predefined upper bounds. The tanh function bounds the correction magnitude.

The scaled difference between the corrected RGB image and $I_l$ yields $R_c$. The final output is:
\begin{equation}
\begin{aligned}
{\hat{I}}_{h}={}&{M}_{f}\odot \mathrm{Clip}\left( {I}_{l}+{R}_{g}+{R}_{l}+{R}_{c}\right) \\
&+\left( 1-{M}_{f}\right)\odot {I}_{l},
\end{aligned}
\label{eq:12}
\end{equation}
where $ \mathrm{Clip}\left( \cdot \right)$ clips pixel values to the valid range.

\subsection{Composite loss and training strategy}\label{sec:3.5}

The total loss combines a weighted pixel loss ${\mathcal{L}}_{\mathrm{wpix}}$, a structural similarity loss ${\mathcal{L}}_{\mathrm{ssim}}$, and a joint semantic and structural constraint loss ${\mathcal{L}}_{\mathrm{ssc}}$:
\begin{equation}
{\mathcal{L}}_{\mathrm{total}}={\mathcal{L}}_{\mathrm{wpix}}+{\mathcal{L}}_{\mathrm{ssim}}+\gamma \left( t\right){\mathcal{L}}_{\mathrm{ssc}}.
\label{eq:13}
\end{equation}
We set $\gamma \left( t\right)$ to zero for the first five epochs, increase it linearly to its full weight over the next five epochs, and keep it fixed thereafter.

\textbf{Fidelity losses.}
The weighted pixel loss ${\mathcal{L}}_{\mathrm{wpix}}$ penalizes pixel-wise absolute differences between the restored image ${\hat{I}}_{h}$ and the high-quality reference image ${I}_{h}$:
\begin{equation}
{\mathcal{L}}_{\mathrm{wpix}}=\frac{1}{\sum _{p} {W}_{p}}\sum _{p} {W}_{p}\left| {\hat{I}}_{h}\left( p\right)-{I}_{h}\left( p\right)\right|,
\label{eq:14}
\end{equation}
where ${W}_{p}$ assigns a uniform baseline to all pixels and increases weights in the fundus field of view and prior regions. The structural similarity loss is ${\mathcal{L}}_{\mathrm{ssim}}=1-\mathrm{SSIM}\left( {\hat{I}}_{h},{I}_{h}\right)$.

\textbf{Joint semantic and structural constraint loss.} We combine complementary constraints to preserve fine structures and improve luminance and color consistency:
\begin{equation}
\begin{aligned}
\mathcal{L}_{\mathrm{ssc}}
&= \lambda_{\mathrm{grad}}\mathcal{L}_{\mathrm{grad}}
 + \lambda_{\mathrm{detail}}\mathcal{L}_{\mathrm{detail}}
 + \lambda_{\mathrm{luma}}\mathcal{L}_{\mathrm{luma}} \\
&\quad + \lambda_{\mathrm{chroma}}\mathcal{L}_{\mathrm{chroma}}
 + \lambda_{\mathrm{color}}\mathcal{L}_{\mathrm{color}}.
\end{aligned}
\label{eq:15}
\end{equation}

These terms compare $\hat{I}_h$ with $I_h$, except
$\mathcal{L}_{\mathrm{color}}$, which compares the color-branch output with $I_h$. $\mathcal{L}_{\mathrm{grad}}$ penalizes horizontal and vertical first-order gradient errors to preserve vessel branch points, optic disc boundaries, and lesion boundaries.
$\mathcal{L}_{\mathrm{detail}}$ penalizes differences in luminance Laplacian responses, encouraging the recovery of fine vessel branches and local texture.
In YCbCr space, $\mathcal{L}_{\mathrm{luma}}$ and
$\mathcal{L}_{\mathrm{chroma}}$ penalize masked luminance $Y$ and chrominance $(C_b,C_r)$ errors, respectively. The low-frequency color loss $\mathcal{L}_{\mathrm{color}}$ penalizes mask-weighted absolute differences between average-pooled chrominance maps.

\section{Experiments}\label{sec:4}

\begin{figure*}[!t]
\centering
\includegraphics[draft=false,scale=1,keepaspectratio,width=.97\textwidth]{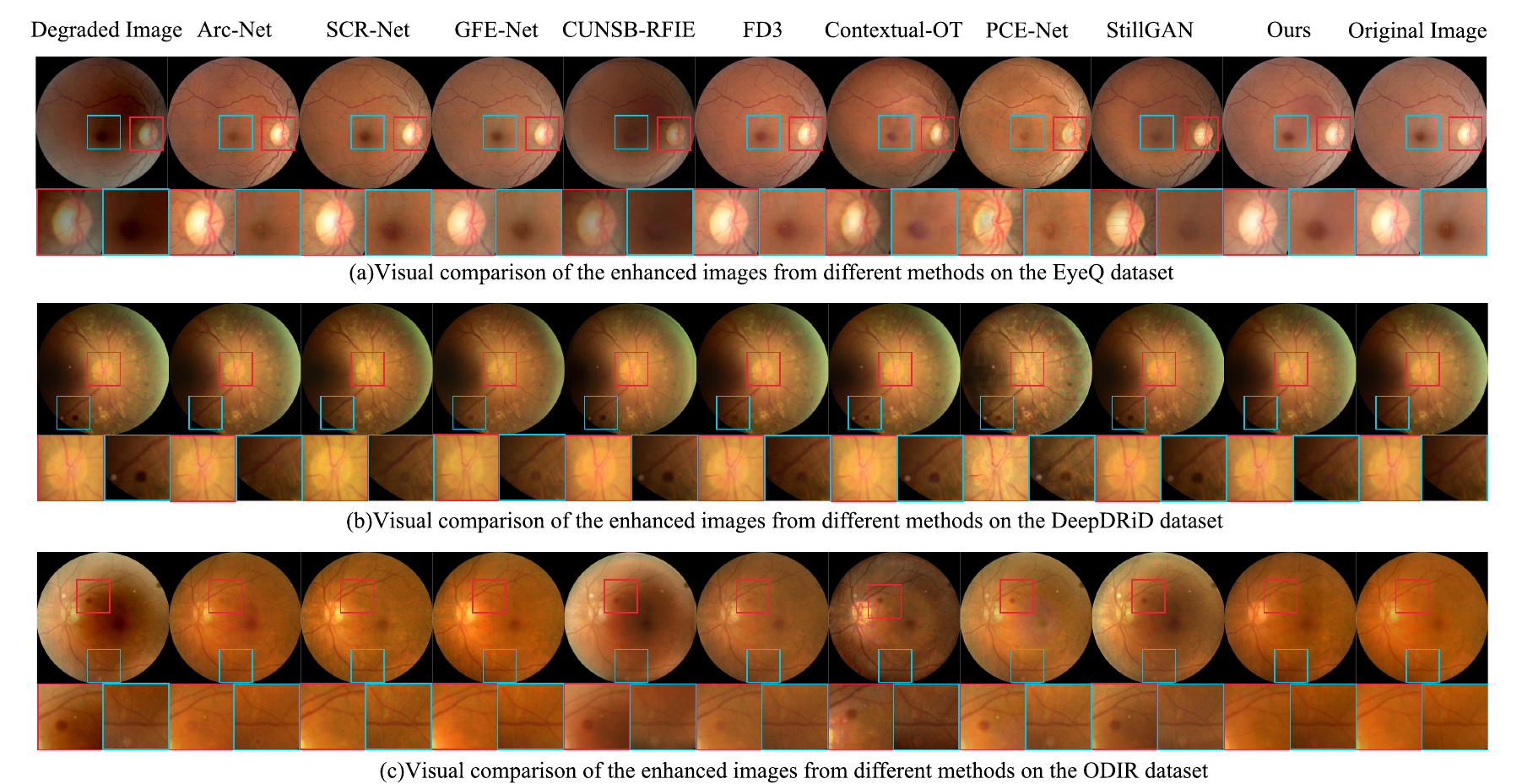}
\caption{Restoration results on (a) EyeQ, (b) DeepDRiD, and (c) ODIR. Each group shows, from left to right, the degraded input, restoration results of the compared methods, and the original high-quality image.}
\label{fig:4}
\end{figure*}

\subsection{Datasets and paired data construction}\label{sec:4.1}

We conduct experiments on EyeQ \cite{ref39}, ODIR \cite{ref40}, and DeepDRiD \cite{ref41}. Dataset splits and evaluation tasks are summarized in \Cref{tab:2}. All experiments use subject-disjoint splits: the original images, their synthetically degraded variants, SDMs, metadata, and reference images associated with a subject are assigned to the same subset.

\begin{table}[H]
\centering
\caption{Dataset splits and tasks. Training, validation, and test sizes count original images before synthetic degradation.}
\label{tab:2}
\footnotesize
\setlength{\tabcolsep}{2.5pt}
\begin{tabularx}{\linewidth}{@{}lccc>{\raggedright\arraybackslash}X@{}}
\toprule
Dataset & Training & Validation & Test & Tasks \\
\midrule
EyeQ & 8,278 & 2,069 & 2,000 & Restoration; DR training \\
ODIR & 5,600 & 1,400 & 1,000 & Restoration \\
DeepDRiD & 742 & 182 & 180 & Restoration; DR grading;  Vessel consistency\\
\bottomrule
\end{tabularx}
\end{table}

\begin{table*}[!t]
\centering
\caption{Quantitative comparison on EyeQ, DeepDRiD, and ODIR.}
\label{tab:3}
\footnotesize
\setlength{\tabcolsep}{0pt}
\begin{tabular}{@{}>{\raggedright\arraybackslash}p{75pt}*{9}{>{\centering\arraybackslash}p{\dimexpr(\textwidth-75pt)/9\relax}}@{}}
\toprule
\multirow{2}{*}[-2pt]{Method} & \multicolumn{3}{c}{EyeQ} & \multicolumn{3}{c}{DeepDRiD} & \multicolumn{3}{c}{ODIR} \\
\cmidrule(lr){2-4}\cmidrule(lr){5-7}\cmidrule(lr){8-10}
 & PSNR\,$\uparrow$ & SSIM\,$\uparrow$ & NIQE\,$\downarrow$ & PSNR\,$\uparrow$ & SSIM\,$\uparrow$ & NIQE\,$\downarrow$ & PSNR\,$\uparrow$ & SSIM\,$\uparrow$ & NIQE\,$\downarrow$ \\
\midrule
Arc-Net \cite{ref42} & 31.867 & 0.948 & 6.399 & 32.243 & \textbf{0.956} & 7.363 & 29.784 & \textbf{0.941} & 6.818 \\
SCR-Net \cite{ref27} & 28.526 & \textbf{0.954} & 6.613 & 25.263 & 0.939 & 7.648 & 23.895 & 0.932 & 6.765 \\
GFE-Net \cite{ref43} & 29.388 & 0.889 & 6.519 & 25.616 & 0.943 & 7.502 & 24.934 & 0.938 & 6.532 \\
CUNSB-RFIE \cite{ref44} & 23.473 & 0.889 & 8.823 & 24.407 & 0.865 & 9.392 & 21.811 & 0.813 & 9.946 \\
FD3 \cite{ref35} & 31.956 & 0.925 & 5.342 & 31.983 & 0.945 & 6.314 & 30.189 & 0.914 & 6.050 \\
Contextual-OT \cite{ref45} & 25.445 & 0.929 & 7.211 & 24.355 & 0.921 & 8.061 & 24.317 & 0.905 & 8.178 \\
PCE-Net \cite{ref28} & 24.940 & 0.907 & 5.397 & 26.171 & 0.890 & 6.030 & 25.638 & 0.850 & 6.216 \\
StillGAN \cite{ref20} & 27.446 & 0.907 & 5.393 & 26.747 & 0.905 & 6.457 & 24.642 & 0.884 & 6.620 \\
CoDAR-Net (Ours) & \textbf{32.960} & 0.930 & \textbf{5.131} & \textbf{35.256} & 0.946 & \textbf{5.643} & \textbf{32.939} & 0.931 & \textbf{5.978} \\
\bottomrule
\end{tabular}
\end{table*}

Paired data are generated from high-quality originals by applying illumination and color variations, halos, nonuniform illumination with hole-like artifacts, bright or dark spots, Gaussian blur, and their combinations. Each original image yields 1, 3, and 16 degraded variants for EyeQ, ODIR, and DeepDRiD, respectively. DR grading uses EyeQ for training and DeepDRiD for testing. Vessel prediction consistency uses the predictions of the same U-Net \cite{ref46} on the original DeepDRiD images as references.

\subsection{Implementation details}\label{sec:4.2}

All inputs are resized to 1024 \ensuremath{\times} 1024. We train on an NVIDIA RTX 5090 with a batch size of 1. The default backbone is SAM ViT-B \cite{ref11}. We use AdamW with a weight decay of 0.01, initial and minimum learning rates of $4\times10^{-4}$ and $1\times10^{-5}$, respectively, and 50 training epochs. The learning rate is warmed up for the first five epochs and then follows cosine decay.
The weights are set to ${\lambda }_{\mathrm{grad}}=0.08$, ${\lambda }_{\mathrm{detail}}=0.34$, ${\lambda }_{\mathrm{luma}}=0.37$, ${\lambda }_{\mathrm{chroma}}=0.13$, and ${\lambda }_{\mathrm{color}}=0.08$.

\begin{table*}[!t]
\centering
\caption{Vessel prediction consistency on DeepDRiD.
References are predicted on originals by the same U-Net
\cite{ref46} trained on DRIVE \cite{ref47}.}
\label{tab:4}
\footnotesize
\renewcommand{\arraystretch}{1}
\setlength{\tabcolsep}{0pt}
\begin{tabular}{@{}>{\raggedright\arraybackslash}p{75pt}*{8}{>{\centering\arraybackslash}p{\dimexpr(\textwidth-75pt)/8\relax}}@{}}
\toprule
Method & IoU\,$\uparrow$ & Dice\,$\uparrow$ & Sensitivity\,$\uparrow$ & Specificity\,$\uparrow$ & AUC\,$\uparrow$ & Connectivity\,$\uparrow$ & SkeletonF1\,$\uparrow$ & clDice\,$\uparrow$ \\
\midrule
Degraded & 0.369 & 0.459 & 0.444 & 0.987 & 0.823 & 0.551 & 0.312 & 0.466 \\
Arc-Net \cite{ref42} & 0.547 & 0.667 & 0.648 & \textbf{0.994} & 0.939 & 0.654 & 0.420 & 0.668 \\
SCR-Net \cite{ref27} & 0.369 & 0.495 & 0.537 & 0.988 & 0.894 & 0.559 & 0.269 & 0.506 \\
GFE-Net \cite{ref43} & 0.443 & 0.578 & 0.618 & 0.988 & 0.920 & 0.603 & 0.317 & 0.583 \\
CUNSB-RFIE \cite{ref44} & 0.317 & 0.425 & 0.406 & 0.984 & 0.813 & 0.538 & 0.238 & 0.438 \\
FD3 \cite{ref35} & 0.582 & 0.700 & 0.698 & 0.992 & \textbf{0.959} & 0.678 & 0.438 & 0.698 \\
Contextual-OT \cite{ref45} & 0.390 & 0.510 & 0.520 & 0.986 & 0.880 & 0.573 & 0.294 & 0.515 \\
PCE-Net \cite{ref28} & 0.395 & 0.533 & \textbf{0.786} & 0.958 & 0.953 & 0.409 & 0.264 & 0.536 \\
StillGAN \cite{ref20} & 0.443 & 0.569 & 0.576 & 0.989 & 0.901 & 0.624 & 0.315 & 0.571 \\
CoDAR-Net (Ours) & \textbf{0.596} & \textbf{0.703} & 0.699 & 0.993 & 0.944 & \textbf{0.683} & \textbf{0.480} & \textbf{0.705} \\
\bottomrule
\end{tabular}
\end{table*}

\begin{figure*}[h]
\centering
\includegraphics[draft=false,scale=1,keepaspectratio,width=\textwidth]{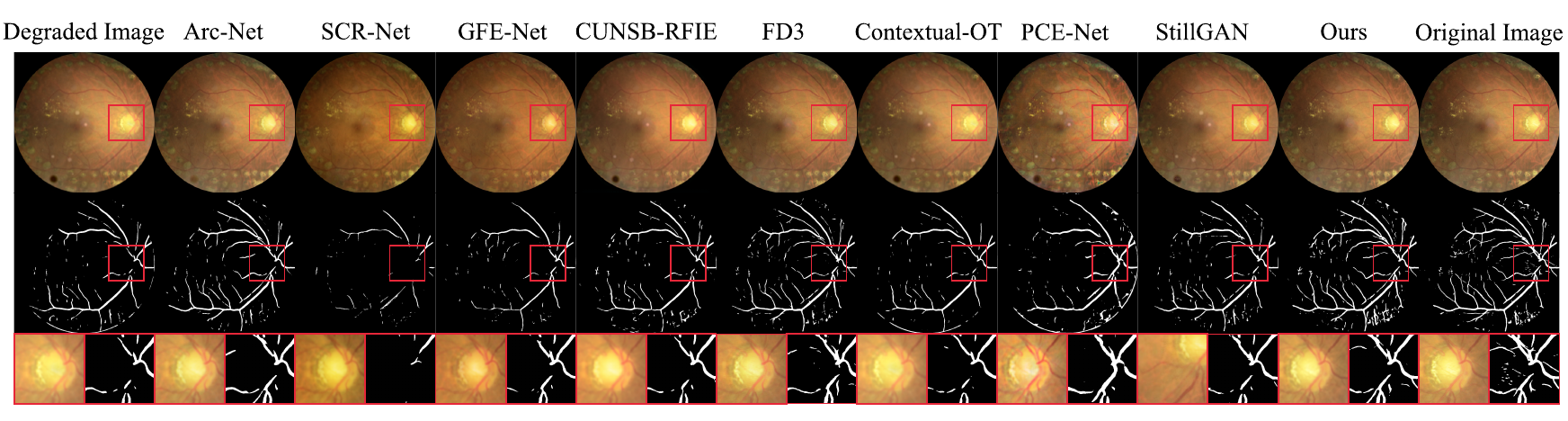}
\caption{Vessel segmentation results on DeepDRiD. Reference masks are U-Net predictions on the original images.}
\label{fig:5}
\end{figure*}

\subsection{Comparison with state-of-the-art methods}\label{sec:4.3}

\textbf{Compared methods.} The compared methods include those using synthetic paired supervision (PCE-Net \cite{ref28}, SCR-Net \cite{ref27}, FD3 \cite{ref35}, GFE-Net \cite{ref43}, and Arc-Net \cite{ref42}) and unpaired learning (CUNSB-RFIE \cite{ref44}, Contextual-OT \cite{ref45}, and StillGAN \cite{ref20}). GFE-Net additionally uses frequency-based self-supervision, while Arc-Net incorporates unsupervised domain adaptation.

As shown in Table~\ref{tab:3} and Figure~\ref{fig:4}, CoDAR-Net achieves the highest PSNR and lowest NIQE on EyeQ, DeepDRiD, and ODIR. These results show improved pixel reconstruction accuracy and NIQE-measured no-reference image quality. The SSIM of CoDAR-Net is lower than that of several competing methods, suggesting that lower reconstruction error and better no-reference quality do not necessarily imply higher local structural similarity.
These methods vary in their handling of global luminance, local degradation, and details. Some fail to correct dark regions, spots, or uneven illumination near the optic disc, while others may introduce color shifts, overenhancement, or reduced vessel contrast. In contrast, CoDAR-Net restores luminance and color while preserving optic disc boundaries, major vessels, and local texture. Enlarged views show clearer fine vessels and reduced local artifacts, with no obvious oversharpening in normal areas.

\textbf{Downstream vessel segmentation consistency.} \Cref{fig:5} shows that degraded inputs can produce discontinuities in major vessels, missing fine branches, and spurious background responses. Enhancement generally improves major vessel continuity, but some methods still recover fine branches incompletely. CoDAR-Net produces clearer structural contrast around the optic disc and in peripheral vascular regions, with more complete connections between major vessels and branches and better preservation of fine vessels in the segmentation outputs.

Compared with the outputs generated by other models, CoDAR-Net achieves the highest IoU, Dice, Connectivity, SkeletonF1, and clDice in \Cref{tab:4}, with relative improvements of 2.350\%, 0.410\%, 0.750\%, 9.570\%, and 1.020\%, respectively, over the best competing method, FD3 \cite{ref35}. The SkeletonF1 gain indicates better vessel skeleton consistency between CoDAR-Net's outputs and the original images. CoDAR-Net thus achieves a better overall balance of region overlap, connectivity, and skeleton consistency.


\begin{table}[t]
\centering
\caption{Effect of enhancement methods on DR grading.}
\label{tab:5}
\footnotesize
\setlength{\tabcolsep}{6pt}
\renewcommand{\arraystretch}{1}
\resizebox{\linewidth}{!}{
\begin{tabular}{@{}lcc@{\qquad}lcc@{}}
\toprule
Method & ACC\,$\uparrow$ & QWK\,$\uparrow$
& Method & ACC\,$\uparrow$ & QWK\,$\uparrow$ \\
\midrule
Degraded & 0.746 & 0.525
& FD3 \cite{ref35} & 0.847 & 0.731 \\
Arc-Net \cite{ref42} & 0.803 & 0.594
& Contextual-OT \cite{ref45} & 0.751 & 0.528 \\
SCR-Net \cite{ref27} & 0.821 & 0.648
& PCE-Net \cite{ref28} & 0.671 & 0.468 \\
GFE-Net \cite{ref43} & 0.841 & 0.710
& StillGAN \cite{ref20} & 0.639 & 0.469 \\
CUNSB-RFIE \cite{ref44} & 0.770 & 0.519
& CoDAR-Net (Ours) & \textbf{0.854} & \textbf{0.777} \\
\bottomrule
\end{tabular}
}
\end{table}

\Needspace{3\baselineskip}
\textbf{Downstream DR grading.} ResNet-50 \cite{ref37} is trained on EyeQ and evaluated on DeepDRiD test images. CoDAR-Net improves accuracy (ACC) and quadratic weighted Cohen's kappa (QWK) by 0.007 and 0.046, respectively, over the second-best method, FD3 \cite{ref35} (\Cref{tab:5}).  These results demonstrate that CoDAR-Net improves grading accuracy and ordinal agreement.

\subsection{Ablation studies}\label{sec:4.4}

\textbf{Loss functions.} We compare four combinations of loss terms to evaluate their joint effect on restoration.

\begin{table}[!htb]
\centering
\caption{Loss function ablation on EyeQ.}
\label{tab:6}
\footnotesize
\setlength{\tabcolsep}{6pt}
\begin{tabular}{@{}ccccc@{}}
\toprule
${\mathcal{L}}_{\mathrm{wpix}}$ & ${\mathcal{L}}_{\mathrm{ssim}}$ & ${\mathcal{L}}_{\mathrm{ssc}}$ & PSNR\,$\uparrow$ & SSIM\,$\uparrow$ \\
\midrule
\textbf{$\surd$} & \textbf{$\times$} & \textbf{$\times$} & 32.429 & 0.928 \\
\textbf{$\surd$} & \textbf{$\surd$} & \textbf{$\times$} & 32.762 & \textbf{0.932} \\
\textbf{$\surd$} & \textbf{$\times$} & \textbf{$\surd$} & 32.438 & 0.928 \\
\textbf{$\surd$} & \textbf{$\surd$} & \textbf{$\surd$} & \textbf{32.960} & 0.930 \\
\bottomrule
\end{tabular}
\end{table}

\Cref{tab:6} shows that adding the SSIM loss improves both PSNR and SSIM, whereas adding the joint semantic and structural constraint loss alone brings only marginal gains. Combining all three losses achieves the highest PSNR, with a further improvement of 0.198 dB over the pixel+SSIM baseline, with only a 0.002 decrease in SSIM. The full loss combination improves pixel reconstruction accuracy while maintaining comparable structural similarity.

\textbf{SDM conditioning.} We replace $C_{\mathrm{SDM}}$ with either a Degradation-aware Map
($C_{\mathrm{deg}}$), containing only degradation information, or a Structure-aware Map ($C_{\mathrm{str}}$), containing only fundus
structure information. As shown in Table\ref{tab:7}, conditioning with $C_{\mathrm{deg}}$ yields higher PSNR than with $C_{\mathrm{str}}$ on EyeQ, but the ranking reverses on DeepDRiD and ODIR. Conditioning with $C_{\mathrm{SDM}}$ yields the highest PSNR across all three datasets while matching or exceeding the SSIM obtained with $C_{\mathrm{str}}$. As shown in \Cref{fig:6}, $C_{\mathrm{deg}}$ guides degradation
correction but provides limited structural protection, whereas
$C_{\mathrm{str}}$ preserves vessel and optic disc morphology but inadequately corrects local luminance and color. $C_{\mathrm{SDM}}$ combines degradation, structure, and edge priors to support restoration and detail preservation, producing fewer discontinuities and omissions in the segmentation results.

\par\addvspace{\intextsep}
\noindent\begin{minipage}{\linewidth}
\centering
\begin{minipage}{\linewidth}
\centering
\captionsetup{hypcap=false}
\captionof{table}{SDM conditioning ablation.}
\label{tab:7}
\footnotesize
\renewcommand{\arraystretch}{1.12}
\setlength{\tabcolsep}{2.8pt}
\begin{tabular}{@{}lrrrrrr@{}}
\toprule
\multirow{2}{*}[-2pt]{Input condition} & \multicolumn{2}{c}{EyeQ} & \multicolumn{2}{c}{DeepDRiD} & \multicolumn{2}{c}{ODIR} \\
\cmidrule(lr){2-3}\cmidrule(lr){4-5}\cmidrule(lr){6-7}
 & PSNR\,$\uparrow$ & SSIM\,$\uparrow$ & PSNR\,$\uparrow$ & SSIM\,$\uparrow$ & PSNR\,$\uparrow$ & SSIM\,$\uparrow$ \\
\midrule
$C_{\mathrm{deg}}$ & 32.476 & 0.929 & 34.628 & 0.945 & 32.358 & 0.928 \\
$C_{\mathrm{str}}$ & 32.211 & 0.930 & 34.797 & 0.946 & 32.567 & 0.930 \\
$C_{\mathrm{SDM}}$ & \textbf{32.960} & \textbf{0.930} & \textbf{35.256} & \textbf{0.946} & \textbf{32.939} & \textbf{0.931} \\
\bottomrule
\end{tabular}
\end{minipage}

\par\medskip
\begin{minipage}{\linewidth}
\centering
\captionsetup{hypcap=false}
\includegraphics[trim=1.5bp 11bp 10.5bp 13bp,clip,width=\linewidth]{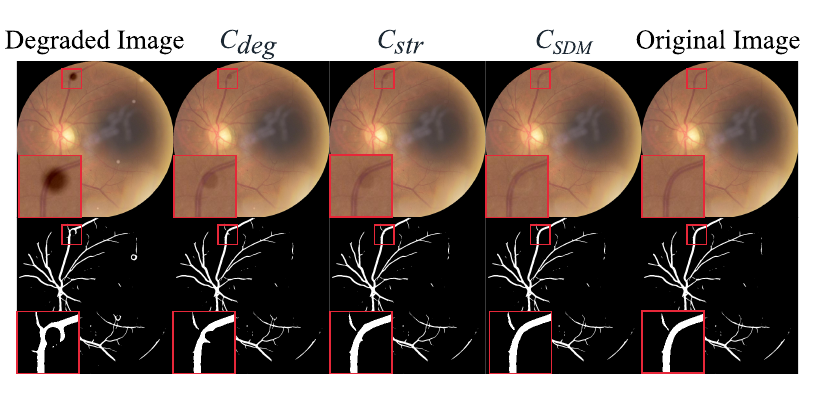}
\captionof{figure}{Restoration and segmentation results on ODIR with conditioning inputs ${C}_{\mathrm{deg}}$, ${C}_{\mathrm{str}}$, and ${C}_{\mathrm{SDM}}$.}
\label{fig:6}
\end{minipage}

\end{minipage}\par\addvspace{\intextsep}

\textbf{Backbone networks.} In \Cref{tab:8}, full fine-tuning of SAM ViT-B \cite{ref11} outperforms standard ViT-B \cite{ref48} and CNN, indicating the benefit of its pretrained structural representations for restoration. Standard ViT-B performs worse than CNN, suggesting that a Transformer backbone alone does not guarantee better restoration. Freezing SAM ViT-B and introducing the dual adapters in \Cref{fig:3}(b) further improves PSNR and SSIM by 1.511 dB and 0.004, respectively, over full fine-tuning. This suggests that lightweight dual-adapter adaptation is better suited to this restoration task.

\begin{table}[H]
\centering
\caption{Ablation of visual backbones and adapter training strategies on EyeQ.}
\label{tab:8}
\footnotesize
\renewcommand{\arraystretch}{1.12}
\setlength{\tabcolsep}{3pt}
\begin{tabular*}{\linewidth}{
  @{\extracolsep{\fill}}lcccc@{}
}
\toprule
Backbone & Encoder training
& Adapter & PSNR\,$\uparrow$ & SSIM\,$\uparrow$ \\
\midrule
CNN & Full training & $\times$ & 31.137 & 0.924 \\
ViT-B \cite{ref48} & Full training
& $\times$ & 30.284 & 0.921 \\
SAM ViT-B \cite{ref11} & Full training
& $\times$ & 31.449 & 0.926 \\
SAM ViT-B \cite{ref11} & Frozen backbone
& \ensuremath{\checkmark} & \textbf{32.960} & \textbf{0.930} \\
\bottomrule
\end{tabular*}
\end{table}

\subsection{Hyperparameter sensitivity}\label{sec:4.5}

\begin{figure}[H]
\centering
\includegraphics[width=\linewidth]{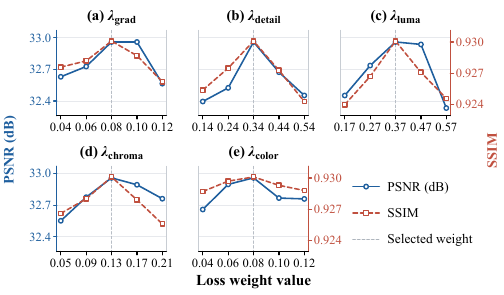}
\caption{Loss-weight sensitivity on EyeQ.}
\label{fig:7}
\end{figure}

We vary each weight in $\mathcal{L}_{\mathrm{ssc}}$ independently on EyeQ, fixing the others (\Cref{fig:7}). The defaults yield the highest PSNR and SSIM among the tested settings.

Detail and luminance weights produce larger PSNR changes over the tested ranges, indicating greater sensitivity to these weights. Increasing the detail weight beyond its selected value lowers PSNR, while a moderate increase in the luminance weight retains near-peak PSNR but reduces SSIM. For gradient and chroma weights, nearby settings can retain similar PSNR while reducing SSIM, highlighting their different effects on pixel fidelity and structural similarity. The low-frequency color weight produces comparatively small variations in both metrics. The immediately lower setting remains close to the peak in both metrics, whereas higher settings reduce both.
\FloatBarrier
\section{Conclusion}\label{sec:5}


In this work, we presented CoDAR-Net, a collaborative degradation- and anatomy-aware network for fundus image restoration. By integrating an explicit Structure and Degradation Map, boundary representations obtained through lightweight adaptation of a frozen SAM, and complementary restoration branches, CoDAR-Net jointly restores global luminance, fine details, and color while preserving retinal anatomy. Experiments on EyeQ, DeepDRiD, and ODIR demonstrate that CoDAR-Net achieves the highest PSNR and lowest NIQE among the compared methods. Improvements in vessel prediction consistency and DR grading performance further support its potential to enhance automated retinal screening. Nevertheless, the framework remains limited by inaccuracies in the coarse priors and the domain gap between synthetic and clinical degradations. Future work will focus on improving prior reliability and adapting the framework to real-world degradations. Cross-device evaluation and validation against manual vessel annotations will further assess its generalization and anatomical fidelity.
\par

{\small
\bibliographystyle{ieeenat_fullname}
\bibliography{main}
}
\end{document}


\clearpage
\makeatletter
\global\Hy@pagecounter=\ReadonlyShipoutCounter\relax
\makeatother
\hypersetup{hypertexnames=false}
\setcounter{page}{1}
\appendix
\setcounter{equation}{0}
\setcounter{figure}{0}
\setcounter{table}{0}

\maketitlesupplementary
\makeatletter
\providecommand{\makeLineNumber}{}
\newcommand{\appinternallinenumbers}{%
  \let\app@linecounter\c@linenumber
  \internallinenumbers
  \let\c@linenumber\app@linecounter}
\makeatother

\Needspace{5\baselineskip}
\section{Datasets and evaluation protocols}
\label{app:datasets}

\Needspace{4\baselineskip}
\subsection{Data preprocessing and degradation generation}
\label{app:preprocessing}
Each image is cropped to the fundus field of view (FOV), padded with black pixels to a square, and resized to $1024\times1024$. The corresponding FOV mask is retained. All images and priors from the same subject are assigned to the same split.

For each degraded variant, one of the seven nonempty combinations of illumination, spots, and blur is independently selected with equal probability. The degradation type and parameters are recorded. A fixed base seed of 2021 is used to ensure reproducible sampling. Brightness factors are sampled in $[0.5,1.4]$ and contrast and saturation factors in $[0.5,1.5]$. The generator adds 5--10 spots, samples the hole diameter at 0.5--0.8 times the image width, and samples Gaussian-blur $\sigma$ in $[5,35)$. Enabled operations follow the order color adjustment, halo, hole, spots, and blur. The illumination setting includes color adjustment, halo, and hole generation.

\Needspace{4\baselineskip}
\subsection{Training and evaluation settings}
The ResNet-50~\cite{ref37} DR classifier is initialized with ImageNet-pretrained weights and trained on EyeQ~\cite{ref39} images with quality label 0. The final checkpoint is selected by validation QWK, and classification loss weights are computed from training-set class frequencies. Training augmentation comprises random cropping, horizontal flipping, random rotation, and color jitter. Validation and test preprocessing use resizing, center cropping, and normalization with the ImageNet mean and standard deviation.

The vessel U-Net~\cite{ref46} uses 32 base channels and is trained on 18 images from the DRIVE~\cite{ref47} training set, with the remaining two used for validation. Its checkpoint is selected by validation foreground Dice. Vessel consistency evaluation keeps its weights and inference settings fixed. Both downstream models use a random seed of 42; the remaining settings are listed in \Cref{tab:app:training}.

Restoration training uses a random seed of 2021, with checkpoints selected by mean validation PSNR. Restoration metrics are averaged arithmetically over images. Evaluation metrics are reported to three decimal places.

\begin{table}[t]
\centering
\caption{Training configurations for the DR classifier and vessel U-Net.}
\label{tab:app:training}
\footnotesize
\setlength{\tabcolsep}{3pt}
\renewcommand{\arraystretch}{1.10}
\begin{tabularx}{\linewidth}{@{}>{\raggedright\arraybackslash}p{.21\linewidth}>{\raggedright\arraybackslash}X>{\raggedright\arraybackslash}X@{}}
\toprule
\textbf{Setting} & \textbf{DR classifier} & \textbf{Vessel U-Net} \\
\midrule
Input & $1024\times1024$ & $1024\times1024$ \\
Output & Five DR grades & Background and vessel \\
\addlinespace[2pt]
Optimizer & AdamW & SGD (momentum 0.9) \\
Batch size & 8 & 1 \\
Epochs & 20 & 200 \\
Learning rate & $2\times10^{-4}$ & 0.01 \\
Schedule & Validation QWK plateau; factor 0.5, patience 2 & Warm-up followed by polynomial decay \\
Weight decay & $1\times10^{-4}$ & $1\times10^{-4}$ \\
\addlinespace[2pt]
Loss & Class-weighted cross-entropy & Weighted cross-entropy + Dice; background:vessel weights $1:2$ \\
\bottomrule
\end{tabularx}
\end{table}

\Needspace{4\baselineskip}
\subsection{Vessel consistency metric definitions}
Let $V_p$ and $V_r$ denote binary vessel predictions on a restored image and its original reference, and $K_p$ and $K_r$ their skeletons. Predictions are thresholded at 0.5 and evaluated within the supplied FOV region of interest (ROI), or over all pixels if no ROI is supplied. Scores are averaged over images.

IoU and Dice measure the overlap between vessel predictions on restored and original images. Sensitivity measures the fraction of reference vessel pixels correctly predicted, while specificity measures the fraction of reference background pixels correctly identified. All four metrics are computed within the evaluation ROI, with higher values indicating better consistency.

\Needspace{4\baselineskip}
\textbf{AUC.} The area under the receiver operating characteristic curve (AUC) is computed within the evaluation ROI using 8-bit vessel probability scores from restored images and binary reference masks from the corresponding original images. Images whose reference masks contain only one class are excluded from the mean AUC.

\textbf{Connectivity.} Let $N_p$ and $N_r$ be the numbers of 8-connected components in $V_p$ and $V_r$. Our score is
\begin{equation}
\operatorname{Connectivity}=\operatorname{Clip}_{[0,1]}\!\left(1-\frac{|N_p-N_r|}{\max(N_r,1)}\right).
\label{eq:app:connectivity}
\end{equation}
It compares component counts rather than complete vessel topology; two empty masks score 1.

\Needspace{8\baselineskip}
\textbf{SkeletonF1 and clDice.} Binary vessel masks are thinned to one-pixel-wide skeletons. Writing $n(\cdot)$ for the number of pixels, define
\begin{equation}
\begin{aligned}
p_s&=\frac{n(K_p\cap K_r)}{n(K_p)}, &
r_s&=\frac{n(K_p\cap K_r)}{n(K_r)},\\
t_p&=\frac{n(K_p\cap V_r)}{n(K_p)}, &
t_r&=\frac{n(K_r\cap V_p)}{n(K_r)}.
\end{aligned}
\label{eq:app:skeleton_ratios}
\end{equation}
SkeletonF1 equals $2p_sr_s/(p_s+r_s)$ with exact skeleton overlap (no distance tolerance); clDice equals $2t_pt_r/(t_p+t_r)$. Both are 1 for two empty masks and 0 if only one is empty or the required overlap is absent.

\Needspace{5\baselineskip}
\section{Implementation details}
\label{app:implementation}

\textbf{Software environment for restoration.} Restoration training and inference use Python 3.11, PyTorch 2.7.1, and torchvision 0.22.1, with a CUDA 12.8 build of PyTorch.

\Needspace{9\baselineskip}
\textbf{Restoration model defaults.} The SAM ViT-B~\cite{ref11} adapter bottleneck ratio is 0.25 (192 channels), with a parallel MLP-adapter scale of 0.5. Global and local residual base scales are 0.2 and 0.1, respectively, and are further modulated by metadata; chrominance residual strength is 0.2. In YCbCr order, color-gain bounds are $(0.10,0.20,0.20)$ and bias bounds are $(0.05,0.10,0.10)$; the final color-residual scale is 1.0.

\Needspace{4\baselineskip}
\subsection{ADPG features and clustering}
ADPG generates priors offline, before restoration training and inference, and is excluded from the restoration-model forward pass. ADPG optimizes a shallow convolutional clustering network for each image. Images use BGR channel order and are normalized to $[0,1]$. The network comprises three $3\times3$ convolutional stages and a $1\times1$ output convolution, producing 128-dimensional pixel embeddings. Each image is optimized for 50 iterations. The argmax class of the current output serves as a pseudo-label; the cross-entropy and spatial losses have weights of 1.0 and 5.0, respectively.

K-means uses seven clusters, five initializations, at most 50 iterations per initialization, a random seed of 9, and a convergence tolerance of $10^{-4}$. K-means is fitted on a randomly sampled subset of pixel features, and cluster labels are then assigned to all pixels in batches. Candidate postprocessing is restricted to the FOV. Eight-connected components are extracted within each cluster, and components smaller than eight pixels are discarded. Brightness and darkness $z$-scores use the component's surrounding annulus; spot, gradient, and vesselness scores use FOV background statistics after trimming the lowest and highest 20\%. Shape descriptors include area, compactness, circularity, solidity, bounding-box occupancy, principal-axis ratio, skeleton density, and annular geometry. The main thresholds are given in \Cref{tab:app:thresholds}.

\begin{table}[!t]
\centering
\caption{Selected ADPG degradation-candidate thresholds. Scores are heuristic; holes are selected using all listed conditions without a score cutoff.}
\label{tab:app:thresholds}
\footnotesize
\setlength{\tabcolsep}{5pt}
\renewcommand{\arraystretch}{1.10}
\renewcommand{\tabularxcolumn}[1]{m{#1}}
\begin{tabularx}{\linewidth}{@{}>{\centering\arraybackslash}m{.20\linewidth}>{\centering\arraybackslash}X@{}}
\toprule
\textbf{Candidate} & \multicolumn{1}{c}{\textbf{Selection criteria}} \\
\midrule
White spot & Area ratio $\leq0.006$; score $\geq0.55$;\newline spot $z\geq1.0$; roundness score $\geq0.42$;\newline bright polarity. \\
\addlinespace[3pt]
Dark spot & Area ratio $\leq0.006$; score $\geq0.55$;\newline spot $z\geq1.0$; roundness score $\geq0.35$;\newline dark polarity. \\
\addlinespace[3pt]
Hole & Area ratio 0.08--0.50; darkness $z\geq0.8$;\newline local contrast $\geq12$; compactness $\geq0.34$;\newline solidity $\geq0.55$; extent $\geq0.22$;\newline vesselness $z\leq0.60$. \\
\addlinespace[3pt]
Halo & Area ratio 0.0015--0.18; score $\geq0.50$;\newline brightness $z\geq0.7$; gradient $z\geq0.8$;\newline annular geometry score $\geq0.15$;\newline thickness $\leq24$. \\
\bottomrule
\end{tabularx}
\end{table}

Scores are weighted heuristic responses, not calibrated probabilities. Spot roundness combines normalized circularity and principal-axis-ratio scores. Hole candidates undergo independent darkness, contrast, shape, and vesselness tests rather than a uniform score cutoff. For structural candidates, the main score thresholds are 0.54 for optic disc, 0.40 for vessel, and 0.46 for lesion. Vessel candidates require area ratio $\leq0.035$, principal-axis ratio $\geq1.5$, and either vesselness $z\geq0.35$ or skeleton density $\geq0.06$. Optic disc candidates require area ratio $\geq0.002$, brightness $z\geq0.65$, and compactness $\geq0.20$; lesion scoring is activated when at least one abnormal-response $z$-score reaches 0.75. Additional conflict tests suppress lesion-like responses explained by vessels or the optic disc. Hole regions take priority over halos and spots, and halos suppress overlapping spots.

\suppressfloats[t]
\Needspace{4\baselineskip}
\subsection{SDM encoding and auxiliary masks}
\Cref{tab:app:palette} lists the SDM color palette. When multiple degradation categories are active, their palette colors are averaged. Vessel, optic disc, and lesion candidates are then overlaid with fill opacities of 0.14, 0.22, and 0.18, boundary opacities of 0.80, 0.92, and 0.86, and boundary radii of one, two, and one pixels, respectively.

\begin{table}[!ht]
\centering
\caption{Color palette for SDM encoding.}
\label{tab:app:palette}
\footnotesize
\setlength{\tabcolsep}{4pt}
\renewcommand{\arraystretch}{1.10}
\begin{tabular*}{\linewidth}{@{\extracolsep{\fill}}lcc@{}}
\toprule
\textbf{Category} & \textbf{Color} & \textbf{RGB} \\
\midrule
Outside FOV & Black & $(0,0,0)$ \\
Normal fundus & Gray & $(150,150,150)$ \\
White spot & Yellow & $(255,255,0)$ \\
Dark spot & Purple & $(180,0,180)$ \\
Hole & Green & $(181,230,29)$ \\
Halo & Dark red & $(136,0,21)$ \\
Vessel & Cyan & $(0,194,255)$ \\
Optic disc & Orange & $(255,159,28)$ \\
Lesion & Off-white & $(245,245,245)$ \\
\bottomrule
\end{tabular*}
\end{table}

\Needspace{3\baselineskip}
For spatial conditioning, the SDM is resized with nearest-neighbor interpolation. A precomputed lookup enumerates degradation-color mixtures and structural fill/edge overlays, mapping RGB values to nine binary semantic channels; overlapping labels may activate multiple channels. Unmatched colors are handled by a color-distance fallback. RGB values are normalized to $[0,1]$ and concatenated with the nine decoded channels. Auxiliary degradation and structure masks are channel-wise unions of their corresponding semantic channels; the edge mask is the ninth channel. SDM support is defined by nonzero RGB values. These derived masks, the proposal mask, and the input-image FOV mask are supplied separately as auxiliary tensors, without adding channels to the 12-channel input.

\Needspace{4\baselineskip}
\subsection{Global metadata organization and normalization}
The 53-dimensional metadata vector concatenates six groups in a fixed order: global illumination (7 dimensions), global color (7), blur (4), background-response statistics and a dark-core threshold (19), structural areas and candidate counts (12), and cluster summary statistics (4). Background statistics comprise the mean, median, and standard deviation of six signals: luminance, grayscale intensity, spot response, gradient, vesselness, and darkness response. Structural and candidate statistics summarize the covered areas and region counts of normal fundus, vessel, optic disc, and lesion regions, together with counts for the four degradation candidate categories.

The illumination median, standard deviation, quartiles, and range are divided by 255, as are the mean, median, and standard deviation of each of the six background signals and the dark-core threshold. Structural pixel counts are divided by image area. Other factors and counts retain their stored values; no dataset-level scaler is fitted. The metadata encoder comprises layer normalization, a $53\to128$ linear layer, GELU, and a $128\to256$ linear layer.

\Needspace{4\baselineskip}
\subsection{Loss weighting and spatial filtering}
The pixel-weight construction uses the mask-smoothing operator
\begin{equation}
A_k(X)=\operatorname{Clip}_{[0,1]}\!\left(\operatorname{AvgPool}_{k\times k}(X)\right),
\label{eq:app:smoothing}
\end{equation}
where $X$ is a single-channel mask and $\operatorname{Clip}$ denotes element-wise clipping. Pooling uses $k\in\{7,9\}$, stride 1, and padding $(k-1)/2$ to preserve spatial resolution.

The candidate-region mask $P$ is constructed from four spatially aligned auxiliary masks:
\begin{equation}
P=A_9\!\bigl(\operatorname{Clip}_{[0,1]}\!(0.35F_s+0.60D+0.25S+0.20E)\bigr),
\label{eq:app:proposal}
\end{equation}
where $F_s$ is the nonzero-SDM support, and $D$, $S$, and $E$ are the decoded degradation, structure, and edge masks.

\Needspace{7\baselineskip}
The reconstruction weight at pixel $p$ is
\begin{equation}
W_p=1+0.5[A_7(F)]_p+0.8[A_7(P)]_p.
\label{eq:app:weights}
\end{equation}
Here, $F$ denotes the input-image FOV mask, and subscript $p$ denotes evaluation at pixel $p$.

Auxiliary masks receive the same $A_7$ smoothing at the loss input. Gradient loss combines FOV, proposal, and edge responses. Luminance loss combines FOV, proposal, degradation, darkness, and squared-darkness responses; chrominance loss uses the same sources without squared darkness. Detail loss combines proposal, degradation, FOV, squared darkness, and edges. Darkness is $1-Y(I_l)$ within the smoothed FOV; its square emphasizes darker pixels. Mask mixtures use fixed weighted sums clipped to $[0,1]$. Detail loss uses a $3\times3$ luminance Laplacian kernel. SSIM is unmasked, using an $11\times11$ Gaussian window with standard deviation 1.5. Low-frequency color loss uses $15\times15$ chrominance average pooling and the smoothed FOV mask.

\Needspace{7\baselineskip}
\section{Model complexity and inference cost}
\label{app:complexity}
The default inference configuration uses $1024\times1024$ inputs, batch size 1, and three warm-up passes. Mean latency is accumulated forward time divided by the number of processed images. For CoDAR-Net, FLOPs and latency include the frozen SAM~\cite{ref11} forward pass but exclude offline ADPG. As shown in \Cref{tab:app:complexity}, its 8.912 M trainable parameters are fewer than those of all compared methods except CUNSB-RFIE~\cite{ref44}. At 1259.880 G FLOPs and 42.560 ms/image, it is faster than StillGAN~\cite{ref20}, CUNSB-RFIE~\cite{ref44}, and FD3~\cite{ref35}, but slower than the other five methods. This places its restoration gains in the context of moderate inference cost rather than the lowest latency.

\par\vspace{6pt}
\noindent\begin{minipage}{\linewidth}
\captionsetup{type=table}
\centering
\caption{Model complexity and inference cost on EyeQ.}
\label{tab:app:complexity}
\footnotesize
\setlength{\tabcolsep}{3pt}
\renewcommand{\arraystretch}{1.65}
\begin{tabular*}{\linewidth}{@{\extracolsep{\fill}}lccc@{}}
\toprule
\multirow{2}{*}{Method} & Params & FLOPs & Latency \\
 & (M)\,$\downarrow$ & (G)\,$\downarrow$ & (ms/image)\,$\downarrow$ \\
\midrule
Arc-Net~\cite{ref42} & 54.420 & 212.830 & 9.250 \\
SCR-Net~\cite{ref27} & 89.283 & 327.260 & 9.830 \\
GFE-Net~\cite{ref43} & 89.300 & 340.112 & 14.460 \\
CUNSB-RFIE~\cite{ref44} & 4.690 & 502.320 & 134.130 \\
FD3~\cite{ref35} & 25.800 & 6145.940 & 421.330 \\
Contextual-OT~\cite{ref45} & 4.470 & 2575.540 & 41.280 \\
PCE-Net~\cite{ref28} & 26.650 & 1405.490 & 29.810 \\
StillGAN~\cite{ref20} & 78.640 & 2142.690 & 45.850 \\
CoDAR-Net (Ours) & 8.912 & 1259.880 & 42.560 \\
\bottomrule
\end{tabular*}
\end{minipage}

\clearpage
\onecolumn
\begingroup
\renewcommand{\makeLineNumber}{}
\noindent\begin{minipage}{\textwidth}
\noindent\begin{minipage}[t]{\dimexpr.5\textwidth-.5\columnsep\relax}
\vspace{0pt}
\setlength{\parindent}{1pc}
\section{Synthetic degradation experiments}
\label{app:synthetic}
\iftoggle{cvprfinal}{}{\appinternallinenumbers\let\makeLineNumber\makeLineNumberLeft}
Using the settings in \Cref{app:preprocessing}, we evaluate illumination, spot, and blur degradations individually and in all combinations on the DeepDRiD~\cite{ref41} test set. \Cref{tab:app:single,tab:app:combined} report the quantitative results, and \Cref{fig:app:degradations} compares restoration results from a shared high-quality original. CoDAR-Net achieves the highest PSNR in all seven settings, although FD3~\cite{ref35} has lower LPIPS for illumination alone and both illumination-based two-factor combinations.
\end{minipage}\hfill
\begin{minipage}[t]{\dimexpr.5\textwidth-.5\columnsep\relax}
\vspace{0pt}
\setlength{\parindent}{1pc}
\iftoggle{cvprfinal}{}{\appinternallinenumbers\let\makeLineNumber\makeLineNumberRight}
\Cref{tab:app:single} shows the largest PSNR gain for spots: 7.499 dB over Arc-Net~\cite{ref42}, with LPIPS reduced from 0.013 to 0.007 relative to the best perceptual baseline (46.15\%). For blur, PSNR improves by 5.004 dB over Arc-Net~\cite{ref42}, although LPIPS is slightly higher than that of FD3~\cite{ref35} (0.030 versus 0.029). 
\end{minipage}
\par\vspace{10pt}
\noindent\begin{minipage}{\textwidth}
\captionsetup{type=table}
\centering
\caption{Quantitative comparison for individual synthetic degradations on DeepDRiD.}
\label{tab:app:single}
\footnotesize
\setlength{\tabcolsep}{3.2pt}
\renewcommand{\arraystretch}{1.22}
\begin{tabular*}{\textwidth}{@{\extracolsep{\fill}}lccccccccc@{}}
\toprule
\multirow{2}{*}{Method} & \multicolumn{3}{c}{Illumination} & \multicolumn{3}{c}{Spots} & \multicolumn{3}{c}{Blur} \\
\cmidrule(lr){2-4} \cmidrule(lr){5-7} \cmidrule(lr){8-10}
 & PSNR $\uparrow$ & SSIM $\uparrow$ & LPIPS $\downarrow$ & PSNR $\uparrow$ & SSIM $\uparrow$ & LPIPS $\downarrow$ & PSNR $\uparrow$ & SSIM $\uparrow$ & LPIPS $\downarrow$ \\
\midrule
Arc-Net~\cite{ref42} & 26.422 & 0.949 & 0.055 & 42.848 & 0.990 & 0.013 & 42.525 & 0.986 & 0.036 \\
SCR-Net~\cite{ref27} & 25.301 & 0.937 & 0.093 & 25.626 & 0.947 & 0.070 & 25.764 & 0.943 & 0.094 \\
GFE-Net~\cite{ref43} & 25.608 & 0.943 & 0.087 & 26.139 & 0.949 & 0.072 & 25.959 & 0.949 & 0.086 \\
CUNSB-RFIE~\cite{ref44} & 17.244 & 0.773 & 0.172 & 33.765 & 0.955 & 0.079 & 34.171 & 0.953 & 0.105 \\
FD3~\cite{ref35} & 28.694 & \textbf{0.961} & \textbf{0.044} & 38.119 & 0.991 & 0.014 & 37.462 & 0.981 & \textbf{0.029} \\
Contextual-OT~\cite{ref45} & 20.076 & 0.867 & 0.133 & 29.745 & 0.962 & 0.042 & 30.414 & 0.964 & 0.069 \\
PCE-Net~\cite{ref28} & 22.144 & 0.848 & 0.180 & 25.388 & 0.885 & 0.152 & 24.923 & 0.895 & 0.155 \\
StillGAN~\cite{ref20} & 19.537 & 0.848 & 0.151 & 36.950 & 0.983 & 0.042 & 37.447 & 0.980 & 0.053 \\
CoDAR-Net (Ours) & \textbf{29.141} & 0.960 & 0.067 & \textbf{50.347} & \textbf{0.998} & \textbf{0.007} & \textbf{47.529} & \textbf{0.991} & 0.030 \\
\bottomrule
\end{tabular*}
\end{minipage}

\par\vspace{10pt}
\begin{minipage}{\textwidth}
\captionsetup{type=figure}
\centering
\includegraphics[width=0.90\textwidth]{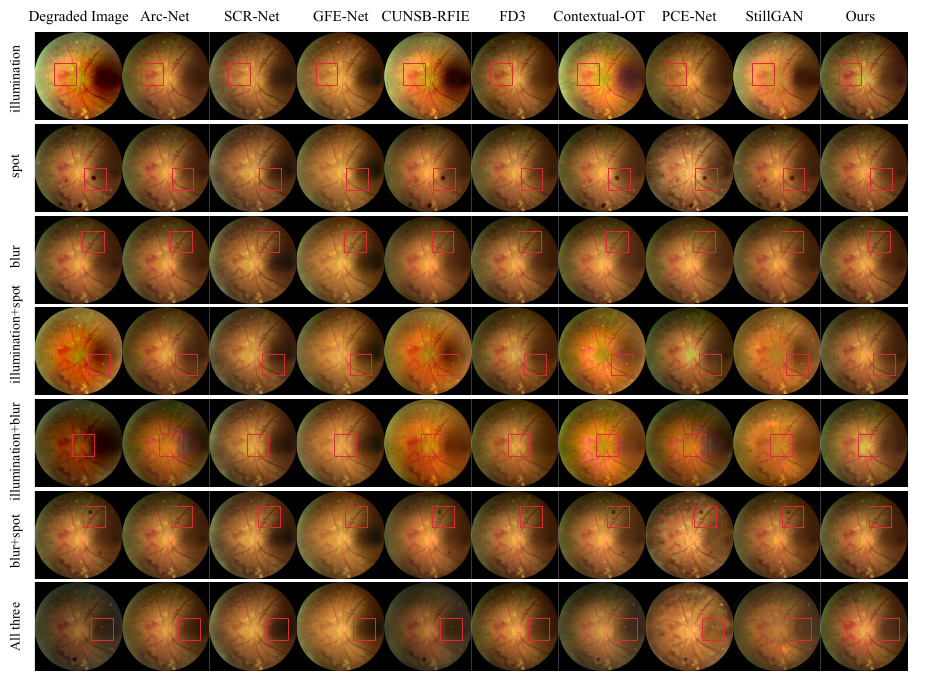}
\caption{Restoration under synthetic degradations on DeepDRiD. All rows originate from the same high-quality image.}
\label{fig:app:degradations}
\end{minipage}

\end{minipage}\par
\endgroup

\clearpage
\twocolumn[\begin{minipage}{\textwidth}
\captionsetup{type=table}
\centering
\caption{Quantitative comparison for combined synthetic degradations on DeepDRiD. A plus sign denotes a degradation combination; All three combines illumination, spots, and blur.}
\label{tab:app:combined}
\footnotesize
\setlength{\tabcolsep}{2.3pt}
\renewcommand{\arraystretch}{1.48}
\begin{tabular*}{\textwidth}{@{\extracolsep{\fill}}lcccccccccccc@{}}
\toprule
\multirow{2}{*}{Method} & \multicolumn{3}{c}{Illumination+Spots} & \multicolumn{3}{c}{Illumination+Blur} & \multicolumn{3}{c}{Blur+Spots} & \multicolumn{3}{c}{All three} \\
\cmidrule(lr){2-4} \cmidrule(lr){5-7} \cmidrule(lr){8-10} \cmidrule(lr){11-13}
 & PSNR $\uparrow$ & SSIM $\uparrow$ & LPIPS $\downarrow$ & PSNR $\uparrow$ & SSIM $\uparrow$ & LPIPS $\downarrow$ & PSNR $\uparrow$ & SSIM $\uparrow$ & LPIPS $\downarrow$ & PSNR $\uparrow$ & SSIM $\uparrow$ & LPIPS $\downarrow$ \\
\midrule
Arc-Net~\cite{ref42} & 26.335 & 0.946 & 0.062 & 26.390 & 0.942 & 0.082 & 41.844 & 0.984 & 0.041 & 26.868 & 0.942 & 0.088 \\
SCR-Net~\cite{ref27} & 25.008 & 0.931 & 0.100 & 25.230 & 0.928 & 0.122 & 25.593 & 0.940 & 0.099 & 24.922 & 0.924 & 0.136 \\
GFE-Net~\cite{ref43} & 25.285 & 0.938 & 0.094 & 25.646 & 0.935 & 0.107 & 25.982 & 0.946 & 0.090 & 25.270 & 0.931 & 0.119 \\
CUNSB-RFIE~\cite{ref44} & 17.312 & 0.768 & 0.190 & 17.331 & 0.762 & 0.216 & 33.204 & 0.943 & 0.129 & 17.223 & 0.758 & 0.234 \\
FD3~\cite{ref35} & 28.708 & \textbf{0.957} & \textbf{0.053} & 28.269 & 0.948 & \textbf{0.064} & 37.363 & 0.979 & 0.035 & 28.492 & 0.946 & 0.071 \\
Contextual-OT~\cite{ref45} & 20.332 & 0.863 & 0.152 & 20.282 & 0.856 & 0.179 & 29.750 & 0.952 & 0.093 & 20.123 & 0.849 & 0.199 \\
PCE-Net~\cite{ref28} & 22.071 & 0.843 & 0.188 & 21.734 & 0.841 & 0.200 & 24.713 & 0.881 & 0.168 & 21.601 & 0.837 & 0.211 \\
StillGAN~\cite{ref20} & 19.732 & 0.848 & 0.164 & 19.565 & 0.835 & 0.185 & 36.002 & 0.971 & 0.076 & 19.529 & 0.833 & 0.199 \\
CoDAR-Net (Ours) & \textbf{29.100} & 0.957 & 0.079 & \textbf{28.699} & \textbf{0.950} & 0.101 & \textbf{45.902} & \textbf{0.989} & \textbf{0.035} & \textbf{28.725} & \textbf{0.947} & \textbf{0.070} \\
\bottomrule
\end{tabular*}
\end{minipage}
\par\vspace{10pt}]

\begin{figure*}[!b]
\centering
\includegraphics[width=\textwidth]{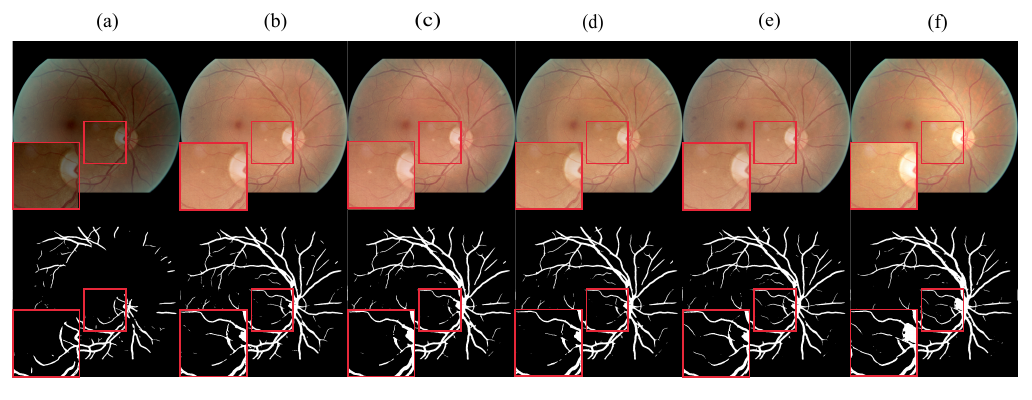}
\caption{Qualitative loss ablation on EyeQ.}
\label{fig:app:loss_ablation}
\end{figure*}

\textbf{Combined degradations.} In \Cref{tab:app:combined}, blur plus spots yields a 4.058 dB PSNR gain (9.70\%) and a 0.005 SSIM gain (0.51\%) over Arc-Net~\cite{ref42}. LPIPS matches FD3~\cite{ref35} at the displayed precision (0.035). The advantage is therefore clearer in pixel fidelity and structural similarity than in LPIPS. With all three degradations, PSNR and SSIM exceed FD3~\cite{ref35} by 0.233 dB (0.82\%) and 0.001 (0.11\%), while LPIPS decreases from 0.071 to 0.070 (1.41\%). The smaller gains indicate that combined degradation remains challenging. FD3~\cite{ref35} retains lower LPIPS for illumination plus spots and illumination plus blur, despite CoDAR-Net's higher PSNR. These rankings show that the benefit depends on both the degradation combination and the evaluation metric.

\Needspace{4\baselineskip}
\textbf{Visual comparison.} The shared original in \Cref{fig:app:degradations} allows corresponding artifacts and anatomical boundaries to be compared. Some methods improve overall brightness but retain local spots or smooth fine vessels. CoDAR-Net combines more even illumination with visible vessel and optic disc boundaries, consistent with its gains in reconstruction and structural similarity.

\Needspace{5\baselineskip}
\section{Qualitative loss ablation}
\label{app:loss_ablation}
\Cref{fig:app:loss_ablation}(b)--(e) follow the four loss configurations in the main-paper ablation table; (a) and (f) show the degraded input and high-quality reference. With partial constraints, some outputs retain local darkness or color deviations, while others show brighter but smoother details. The full combination gives more balanced brightness and color, clearer vessel edges, and more continuous local texture. Its vessel predictions contain fewer visible breaks and more complete branches.

\FloatBarrier

\Needspace{5\baselineskip}
\section{DSRM branch configuration ablation}
\label{app:branches}
\begin{figure*}[!b]
\centering
\includegraphics[width=\textwidth]{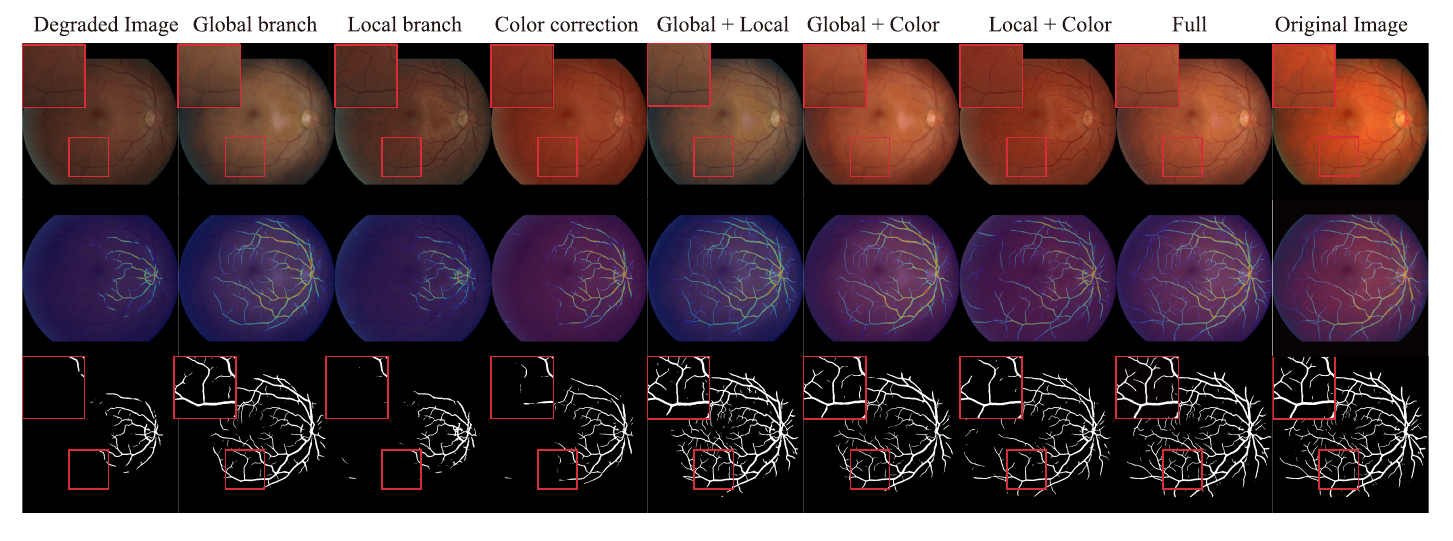}
\caption{DSRM branch results on EyeQ. Rows show fundus images, Grad-CAM maps, and vessel predictions. Grad-CAM~\cite{selvaraju2017gradcam} uses gradient-weighted features from a fixed vessel U-Net to visualize regions contributing to vessel prediction. Warmer colors indicate greater relative attribution.}
\label{fig:app:branches}

\vspace*{18mm}
\end{figure*}

We compare restoration quality and downstream vessel consistency across DSRM branch configurations on EyeQ (\Cref{tab:app:branches,fig:app:branches}). Global, Local, and Color denote the global residual, local detail, and color correction branches, respectively; Full uses all three.

\begin{table}[!ht]
\noindent\begin{minipage}{\linewidth}
\captionsetup{type=table}
\centering
\caption{DSRM branch ablation on EyeQ.}
\label{tab:app:branches}
\footnotesize
\setlength{\tabcolsep}{3pt}
\begin{tabular*}{\linewidth}{@{\extracolsep{\fill}}lcccc@{}}
\toprule
Configuration & PSNR\,$\uparrow$ & SSIM\,$\uparrow$ & IoU\,$\uparrow$ & Dice\,$\uparrow$ \\
\midrule
Degraded & 24.884 & 0.842 & 0.460 & 0.563 \\
Global branch & 29.185 & 0.910 & 0.547 & 0.653 \\
Local branch & 25.688 & 0.870 & 0.555 & 0.663 \\
Color correction & 25.996 & 0.867 & 0.488 & 0.595 \\
Global+Local & 30.097 & 0.919 & 0.646 & 0.750 \\
Global+Color & 31.832 & 0.923 & 0.569 & 0.671 \\
Local+Color & 26.921 & 0.890 & 0.591 & 0.700 \\
Full (Ours) & \textbf{32.960} & \textbf{0.930} & \textbf{0.673} & \textbf{0.773} \\
\bottomrule
\end{tabular*}
\end{minipage}

\end{table}

Global gives the highest single-branch PSNR and SSIM, whereas Local gives the highest IoU and Dice. This difference separates the benefit to overall reconstruction from the benefit to vessel prediction consistency. Color alone has the lowest SSIM, IoU, and Dice among single branches, although its PSNR exceeds Local's. Color adjustment alone is therefore insufficient to recover both overall image quality and vessel structure.

\newpage
Global+Color gives the best two-branch PSNR and SSIM, while Global+Local gives the best IoU and Dice. These rankings indicate that color correction and local detail recovery complement global restoration in different ways. Local+Color has lower PSNR and SSIM than both alternatives. The full model leads all four metrics: relative to degraded inputs, PSNR increases by 8.076 dB, and SSIM, IoU, and Dice improve by 10.45\%, 46.30\%, and 37.30\%, respectively. Compared with Global+Local, IoU and Dice increase by 4.18\% and 3.07\%.

In \Cref{fig:app:branches}, the full model's Grad-CAM~\cite{selvaraju2017gradcam} attribution follows major vessels and peripheral branches, whereas the degraded-input and Local-only maps cover a more limited part of the vessel tree. The corresponding vessel predictions show fewer visible breaks and more complete branches. This spatial agreement complements the IoU and Dice gains, indicating that the improvement extends beyond overall brightness and color.

\Needspace{5\baselineskip}
\section{Discussion and limitations}
\label{app:limitations}
\begin{figure}[H]
\centering
\includegraphics[width=\linewidth]{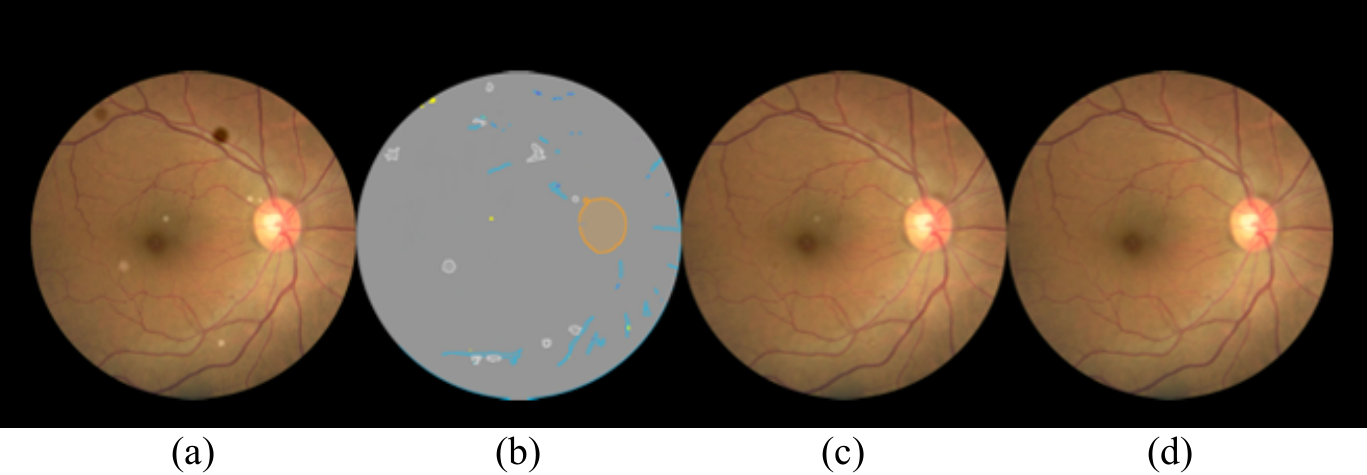}
\caption{A failure case. (a) Degraded input; (b) ADPG-generated SDM; (c) CoDAR-Net output; (d) high-quality reference.}
\label{fig:app:failure}
\end{figure}

Although CoDAR-Net achieves strong overall quantitative performance and satisfactory restoration in most qualitative examples, some challenging cases remain insufficiently restored. \Cref{fig:app:failure} presents a representative failure case, including the degraded input, its SDM, the CoDAR-Net output, and the high-quality reference. Some spots remain in the restored image, whose appearance is not fully recovered to match the reference.

\Needspace{8\baselineskip}
The SDM incompletely marks vessel structures and misclassifies a few spot regions. ADPG assigns region categories using clustering results and regional features, so weak contrast or similar local appearances can make vessels and artifacts difficult to distinguish. In this example, the incomplete vessel cues and spot-label errors coincide with residual spots after restoration. They may weaken spatial guidance for local correction and detail preservation, although the example alone does not establish their individual contributions. SSIM or LPIPS is not optimal in some settings, also suggesting room to improve local appearance consistency while balancing degradation suppression and anatomical restoration.

Future work will focus on improving restoration in regions where degradation and anatomy are difficult to distinguish, while better balancing spot removal, fine vessel preservation, and local appearance consistency.
\FloatBarrier

{\small
\bibliographystyle{ieeenat_fullname}
\bibliography{main}
}